\pdfoutput=1

\documentclass[10pt,twocolumn,letterpaper]{article}

\usepackage[pagenumbers]{cvpr} %
\usepackage{booktabs}
\usepackage{multirow}
\usepackage{threeparttable}
\usepackage{tabularx}
\usepackage[table]{xcolor}

\usepackage{arydshln}
\expandafter\let\csname endtabular*\endcsname\endtabular

\definecolor{msSection}{HTML}{F0F0F2}
\definecolor{msMean}{HTML}{F7F7F9}
\definecolor{msOurs}{HTML}{F3EEFA}
\definecolor{msMeanOurs}{HTML}{E8DDF5}
\definecolor{msAccent}{HTML}{76529A}
\definecolor{msDivider}{HTML}{B7B7BF}
\definecolor{msLink}{HTML}{9966CC}

\providecommand{\pfdelta}[2]{%
    #1\textsuperscript{\textcolor{msAccent}{\ensuremath{#2}}}%
}

\providecommand{\pfratio}[2]{%
    #1\textsuperscript{\textcolor{msAccent}{\ensuremath{#2\%}}}%
}

\usepackage{tcolorbox}
\definecolor{p2fLightPurple}{RGB}{245,241,250}
\definecolor{p2fPurpleBorder}{RGB}{207,190,227}

\newtcolorbox{p2fbox}{
    width=\linewidth, colback=p2fLightPurple, colframe=p2fLightPurple,
    boxrule=0pt, sharp corners, boxsep=0pt,
    left=6pt, right=6pt, top=5pt, bottom=5pt,
    before skip=6pt, after skip=6pt, fontupper=\small}
    
\usepackage{algorithm}
\usepackage{algpseudocode}

\usepackage{microtype}

\definecolor{cvprblue}{rgb}{0.21,0.49,0.74}
\usepackage{balance}
\usepackage[pagebackref,breaklinks,colorlinks,allcolors=cvprblue]{hyperref}

\def\confName{CVPR}
\def\confYear{2027}

\title{\raisebox{-0.06em}{\includegraphics[height=0.87em]{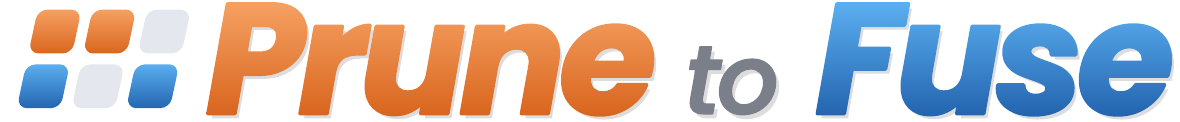}}: Multi-sensor Fusion as a Token Pruning Problem\\ for Vision-Language Models}

\author{
Haitian Zhang \quad Junzhe Zhou \quad Luxi Li \quad Mohan Liu \quad Lin Wang$^{*}$\\
EmPACT Lab, School of EEE, Nanyang Technological University, Singapore\\
{\tt\small \{haitian003, junzhe005, n2506029a\}@e.ntu.edu.sg, \{mohan.liu, linwang\}@ntu.edu.sg}\\[0.3em]
{\small Project page: \url{https://empactlab.github.io/P2F/}}
}

\begin{document}
\twocolumn[{%
\renewcommand\twocolumn[1][]{#1}%
\maketitle
\begin{center}
    \vspace{-1.5em}%
    \includegraphics[width=\textwidth]{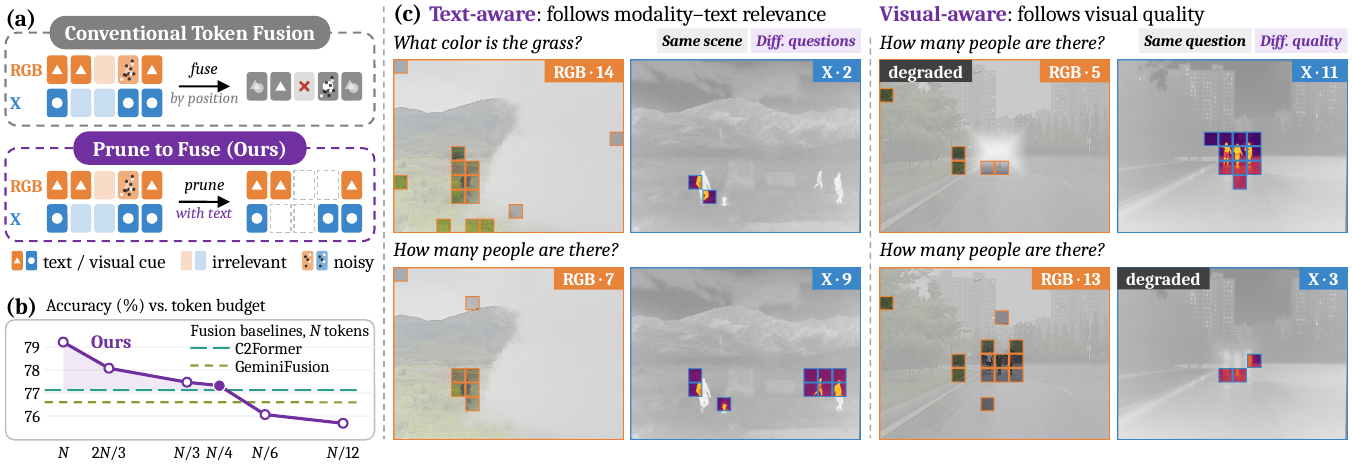}
    \vspace{-1.2em}%
\captionof{figure}{%
    \textbf{Multi-sensor fusion as token pruning for vision-language models.}
(a)~Existing token fusion \cite{DualVision,TokenFusion, Geminifusion,C2Former} merges RGB and auxiliary-sensor ($X$)
tokens position by position, which can
\emph{dilute modality-specific evidence at informative locations
while retaining irrelevant or noisy content elsewhere}.
\textbf{Prune to Fuse} instead fuses by pruning across sensors,
keeping tokens with text-related or visual cues under a shared budget
while avoiding cross-sensor duplicates.
    (b)~Mean accuracy on RGB--thermal VQA with Qwen2.5-VL-3B \cite{Qwen2.5}
    as the token budget decreases from $N$ to $N/12$;
    horizontal lines mark fusion baselines that use all $N$ tokens.
    (c)~The retained tokens adapt to the input.
    \textbf{Text-aware}: for the same scene, different questions
    shift the selection between RGB and $X$
    according to modality--text relevance.
    \textbf{Visual-aware}: for the same question,
    the selection moves away from the degraded sensor.
    Tags give the number of tokens kept per sensor.
}
    \label{fig:teaser}
\end{center}%
\vspace{0.5em}%
}]

{\let\thefootnote\relax\footnotetext{$^{*}$Corresponding author.}}

\begin{abstract}
Multi-sensor vision-language models can resolve ambiguities in one sensor's observations by drawing on complementary evidence from another.
Existing methods typically fuse tokens across modalities into a single representation at each location.
However, this fixed allocation can \textbf{dilute modality-specific evidence} where both sensors are informative and \textbf{waste tokens} where their observations are uninformative or noisy.
We formulate multi-sensor fusion as a \textbf{token pruning problem} and introduce \textbf{Prune to Fuse (P2F)}, which shifts from competition between paired tokens at each location to \textbf{global competition across sensors and locations} under a shared budget.
\textbf{Cross-modal interaction} first exchanges cues between paired tokens, which informs selection and preserves the cues of discarded tokens. \textbf{Cross-modal pruning} then ranks tokens by question relevance and visual quality with two lightweight heads and selects them greedily while rewarding newly covered question words, naturally suppressing cross-sensor redundancy.
To address the limited scale of existing multi-sensor benchmarks, we introduce \mbox{\textbf{SensorVQA}}, with RGB--thermal and RGB--depth datasets that label whether each question requires RGB, the auxiliary sensor, or either; its QA pairs are generated by GPT-6 Astra and verified by humans.
On both datasets, P2F outperforms the best position-wise fusion baseline at matched token budgets, improving mean accuracy by up to 2.66 points.
Zero-shot tests on two existing benchmarks confirm this advantage.
With Qwen2.5-VL-3B on RGB--thermal VQA, P2F remains ahead even at \textbf{one quarter of the reference budget} (48 visual tokens). \textit{Data, models, and code are public.}
\end{abstract}   
\section{Introduction}
\label{sec:intro}

Multi-sensor systems capture complementary properties of a scene,
supporting robust perception under challenging
conditions~\cite{NYU_Depth,DEOE,MFNET,Lidar_survey}.
Thermal cameras can reveal pedestrians in darkness or
smoke~\cite{FMB,MFNET}, while depth sensors directly measure distances
to surrounding surfaces~\cite{NYU_Depth}.
These cues support tasks such as object
detection~\cite{FAOD,iaboni2026tri,chen2022multimodal} and semantic
segmentation~\cite{li2024stitchfusion,zhang2023cmx,zhang2023delivering,Geminifusion}.
More recently, vision-language models
(VLMs)~\cite{Qwen2.5,Clip,VLM_Survey} have begun to use multi-sensor
inputs~\cite{DualVision,DRIVEXQA} for scene understanding tasks such as
visual question answering (VQA)~\cite{antol2015vqa}.

Existing multi-sensor models commonly fuse the feature maps of two
modalities into a single map~\cite{li2024stitchfusion,UMSS,brodermann2025cafuser,zhang2023cmx}
or merge each pair of spatially corresponding tokens into
one~\cite{TokenFusion,Geminifusion,kim2024token,DualVision}.
Passing a single representation per location to subsequent layers
keeps downstream computation bounded, but this fixed, position-wise
allocation has three limitations (Fig.~\ref{fig:teaser}(a)).
\textbf{(1) Loss of modality-specific evidence.} When \emph{both tokens
carry distinct cues}, merging them can discard details needed to answer
the question.
\textbf{(2) Wasted token budget.} When \emph{neither token is
informative}, the location still consumes a token.
\textbf{(3) Interference from noise.} When \emph{one token is noisy},
merging it with its counterpart can obscure reliable evidence from the
other sensor.

\textbf{Using token pruning for fusion.} We therefore turn to token
pruning, which aims to retain as much task-relevant information as
possible with fewer tokens~\cite{kong2022spvit,kim2022learned,FastV,SparseVLM}.
This objective aligns closely with that of efficient multi-sensor
fusion, where complementary evidence from different sensors must fit
within a shared token budget.
Pruning can retain both tokens at a location when they carry distinct
cues, discard both when neither is informative, or keep only the
reliable one when the other is noisy.
Instead of competing in pairs at each location, tokens then compete
\textbf{globally across sensors and locations}, so the allocation follows
\emph{where the evidence lies and which sensor provides it}.

\textbf{P2F framework.} We introduce \textbf{Prune to Fuse (P2F)}, which
selects tokens across sensors under a shared budget. Two principles
guide this selection (Fig.~\ref{fig:teaser}(c)).
\textbf{(1) Modality--text relevance.} For the same RGB--depth pair, a
question about an object's color should favor RGB tokens, whereas one
about its distance should favor depth tokens.
\textbf{(2) Visual quality of each modality.} Even for a fixed question,
selection should favor the sensor that captures the evidence more
clearly, \eg, when counting pedestrians at night or in smoke, thermal
tokens should outrank dark or noisy RGB ones.
After \textbf{cross-modal interaction} shares cues between sensors, \textbf{cross-modal pruning} scores relevance and quality with two lightweight heads and rewards newly covered question words, naturally suppressing cross-sensor redundancy.

\textbf{SensorVQA benchmark.} Existing multi-sensor VQA benchmarks~\cite{RGB-Th-Bench,DualVision,DRIVEXQA} are limited in annotation quality, coverage of sensor-dependent questions, or the number of manually verified QA pairs (Tab.~\ref{tab:sensorvqa_benchmark_comparison}). We therefore introduce \textbf{SensorVQA}, a benchmark of 19,385 questions on RGB--thermal and RGB--depth pairs, generated with GPT-6 Astra~\cite{GPT6_Astra} and manually verified (Sec.~\ref{sec:sensorvqa}). Each question is labeled by whether it requires RGB, requires the auxiliary sensor, or can be answered from either, enabling evaluation of how well a model draws on each sensor. With Qwen2.5-VL-3B at the same token budget, P2F outperforms the strongest position-wise baseline by 2.09 points on RGB--thermal and 2.66 points on RGB--depth, and this advantage generalizes to two existing benchmarks~\cite{SpatialBench, DualVision} without fine-tuning. On RGB--thermal, P2F remains ahead even with a quarter of the budget (48 of 192 tokens; 77.32\% vs.\ 77.13\%, Fig.~\ref{fig:teaser}(b)).

\begin{table}[t]
\centering
\footnotesize
\setlength{\tabcolsep}{2.5pt}
\renewcommand{\arraystretch}{1.12}
\renewcommand{\tabularxcolumn}[1]{m{#1}}
\newcommand{\auxsensor}[1]{\textsuperscript{\normalfont #1}}

\caption{\textbf{Multi-sensor VQA benchmarks.} Modality labels mark
whether a question needs RGB, the auxiliary sensor, or either.
All SensorVQA pairs (16,143 train, 3,242 test) are human-verified.}
\label{tab:sensorvqa_benchmark_comparison}

\begin{tabularx}{\linewidth}{
  @{}l@{\hspace{2pt}}
  >{\centering\arraybackslash}X
  l
  >{\columncolor{msMean}[\tabcolsep][0pt]}r@{}
}
\toprule
Benchmark
  & \makebox[0pt][c]{Modality labels}
  & \multicolumn{1}{c}{Annotator}
  & Verified QA \\
\midrule
RGB-Th-Bench\auxsensor{T}~\cite{RGB-Th-Bench}
  & $\times$ & Human & NR \\
DV-500\auxsensor{T}~\cite{DualVision}
  & $\times$ & \mbox{Claude 3.5 Sonnet v2~\cite{Sonnet3.5}} & NR \\
DriveXQA\auxsensor{DEL}~\cite{DRIVEXQA}
  & $\times$ & GPT-4o~\cite{GPT4o} & $\approx 5{,}100$ \\
SpatialBench\auxsensor{D}~\cite{SpatialBench}
  & $\times$ & GPT-4o~\cite{GPT4o} + Human & 174 \\
SPAR-Bench\auxsensor{D}~\cite{SPAR-Bench-RGBD}
  & $\times$ & 3D rules + Human & 7,207 \\
\midrule
\rowcolor{msOurs}
\textbf{SensorVQA}\auxsensor{T/D}
  & $\checkmark$
  & GPT-6 Astra~\cite{GPT6_Astra} + Human
  & \cellcolor{msMeanOurs}\textbf{19,385} \\
\bottomrule
\end{tabularx}

\smallskip
\begin{minipage}{\linewidth}
\raggedright
T = thermal, D = depth, E = event, L = LiDAR.
NR = manual review count not reported.
The DriveXQA count is estimated from its 5\% audit.
\end{minipage}
\end{table}

\begin{p2fbox}
\textbf{Contributions.} We formulate multi-sensor fusion as a token pruning problem and introduce \textbf{P2F}, which selects tokens across sensors by question relevance, visual quality, and coverage of question words. We also present \textbf{SensorVQA}, a human-verified benchmark with question-level modality-dependence labels.
\end{p2fbox}
\begin{figure*}[t]
    \centering
    \includegraphics[width=\textwidth]{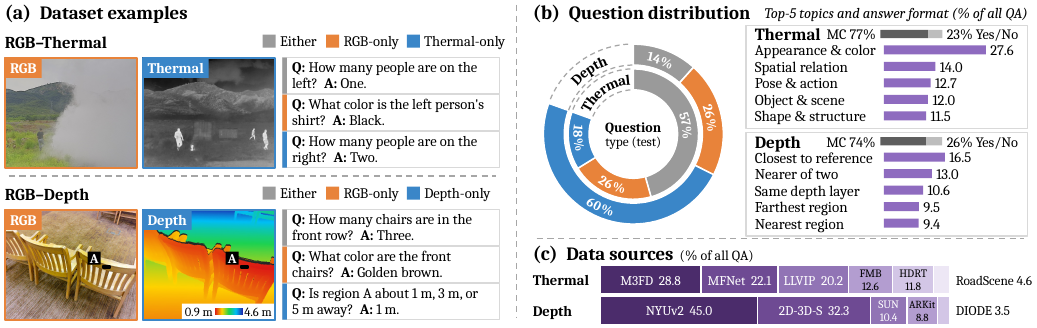}
    \vspace{-1.6em}
    \caption{%
        \textbf{Overview of the multi-sensor VQA benchmark.}
        (a)~Examples from the RGB--Thermal and RGB--Depth subsets. Each image pair comes with questions
        whose answers require the RGB image, the auxiliary sensor, or either of them, indicated by the
        bar beside each question.
        (b)~Question distribution. The rings show the share of evidence types in the test sets
        (inner: RGB--Thermal; outer: RGB--Depth). The panels list the five most frequent
        question topics and the answer formats (multiple choice vs.\ yes/no) as percentages of all QA pairs.
        (c)~Image sources, as percentages of all QA pairs in each subset.}
    \label{fig:dataset}
\end{figure*}

\section{Related Work}
\label{sec:related}

\textbf{Multi-Sensor Fusion.} Multi-sensor fusion exploits complementary sensors, typically at near single-modality cost. \textit{At the feature-map level}, modality-specific features are merged into a single map~\cite{li2024stitchfusion,brodermann2025cafuser,UMSS,cbam_detection}, \eg, by addition in RTFNet~\cite{RTFNet}, gated aggregation in SA-Gate~\cite{SAGate}, reliability-aware masks or gates~\cite{chen2019selective,chen2022learning,kim2026quality}, or cross-modal rectification and attention in CMX~\cite{zhang2023cmx}. \textit{At the token level}~\cite{wan2025sigma,wang2023unitr}, TokenFusion~\cite{TokenFusion} replaces uninformative tokens with aligned ones from another modality, and GeminiFusion~\cite{Geminifusion} combines intra- and inter-modal attention at corresponding locations with linear cost. Both keep a \emph{fixed spatial allocation}, with the same number of features or tokens per location, regardless of where the evidence lies.

\textbf{Multimodal Fusion in VLMs.} VLMs map images into the language model via a vision encoder and projector~\cite{LLava,Qwen2.5}, and some align further modalities through a unified encoder~\cite{han2024onellm}. For multi-sensor inputs, a simple approach feeds each sensor as a separate image~\cite{SpatialBench}, retaining all evidence but doubling the visual tokens. Others add a dedicated branch for the auxiliary sensor, such as the depth connector of SpatialRGPT~\cite{cheng2024spatialrgpt}, or fuse the sensors before the LLM, \eg, through patch-level RGB--infrared cross-attention in DualVision~\cite{DualVision} or a dual cross-attention projector in DriveXQA~\cite{DRIVEXQA}. These designs fix each sensor's token count in advance, regardless of the question or sensor quality.

\begin{figure*}[t]
    \centering
    \includegraphics[width=\textwidth]{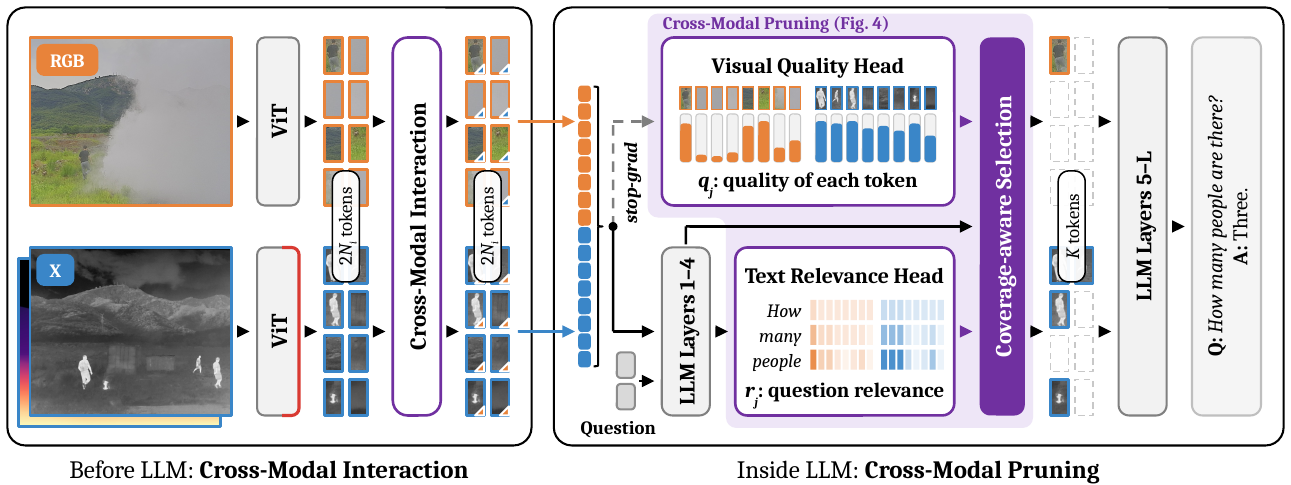}
    \vspace{-1.6em}
\caption{%
    \textbf{Overview of P2F.}
    \emph{Before the LLM}, the RGB image and the auxiliary-sensor
    image ($X$) are encoded by two ViT streams, and a cross-modal
    interaction module exchanges information between them in
    their final two blocks, producing $2N_i$ visual tokens.
    \emph{Inside the LLM}, all $2N_i$ tokens and the question pass
    through layers 1--4.
    Cross-modal pruning then scores every visual token with two heads:
    the Visual Quality Head estimates its quality $q_j$ from the
    pre-LLM features under stop-gradient, and the Text Relevance
    Head estimates its relevance $r_j$ to the question from the
    layer-4 states.
    Coverage-aware selection combines the two scores and keeps
    $K$ tokens from either sensor, rewarding newly covered question
    words; only these enter
    layers 5--$L$, which generate the answer.
    Fig.~\ref{fig:heads} details both heads.}
    \label{fig:framework}
\end{figure*}

\textbf{Visual Token Pruning.} Visual token pruning removes less informative tokens to reduce computation while preserving performance. \textit{In vision transformers}, token importance is estimated from visual features: DynamicViT~\cite{DynamicViT} progressively removes redundant tokens with lightweight prediction modules, and SPViT~\cite{kong2022spvit} aggregates less informative tokens into a package token to preserve context. \textit{In vision--language models}, FastV~\cite{FastV} ranks visual tokens by attention in an early language-model layer and drops low-scoring ones from later layers. SparseVLM~\cite{SparseVLM} uses question-relevant text tokens to rate visual tokens inside the language model, progressively pruning them and recycling pruned ones into compact tokens. VisionZip~\cite{VisionZip} selects dominant tokens using vision-encoder attention and merges the rest into contextual tokens before the language model. ReDiPrune~\cite{yu2026rediprune} and MMTok~\cite{dong2026mmtok} further reduce redundancy via max-min diversity and multimodal coverage, respectively. These methods target RGB inputs and score tokens regardless of which sensor provides the evidence or how reliable it is.

\vspace{-2pt}
\begin{p2fbox}
\textbf{Key Insight.} Despite serving different roles, multi-sensor fusion and token pruning
share the goal of \emph{retaining as much useful information as possible
within a limited budget}. \textbf{P2F} therefore performs fusion through token pruning,
shifting from \emph{competition between paired tokens at each location}
to \emph{global competition across sensors and locations}
under a shared budget, thereby making more effective use of each retained token.
\end{p2fbox}
\section{SensorVQA}
\label{sec:sensorvqa}

\textbf{Motivation and Key Features.}
Existing multi-sensor VQA benchmarks are limited in question balance,
annotation verification, evaluation scale, or modality-dependence labels
(Tab.~\ref{tab:sensorvqa_benchmark_comparison}).
DV-500\textsuperscript{T}~\cite{DualVision} contains only yes/no questions,
54\% of which involve color cues by our count, emphasizing RGB appearance.
DriveXQA\textsuperscript{DEL}~\cite{DRIVEXQA} provides large-scale GPT-4o
annotations but manually audits only 5\% of them, and scores free-form
answers with text-similarity metrics or model-based judgments, making
correctness assessment less certain.
RGB-Th-Bench\textsuperscript{T}~\cite{RGB-Th-Bench} and
SpatialBench\textsuperscript{D}~\cite{SpatialBench} are carefully annotated
but small, with 1,624 questions on only 29 image pairs and 174 spatial
questions, respectively.
SPAR-Bench\textsuperscript{D}~\cite{SPAR-Bench-RGBD} is larger and manually
verified but lacks per-question labels of which sensor supplies the
required evidence.
We therefore introduce \textbf{SensorVQA}, with
\emph{19,385 human-verified QA pairs},
\emph{closed-form yes/no and multiple-choice answers}, and
\emph{modality-dependence labels}.

\textbf{Construction and Statistics.}
We construct SensorVQA in three steps.
\textbf{(1) Image selection.}
We curate image pairs from existing
RGB--thermal~\cite{M3FD,MFNET,LLVIP,FMB,HDRT,RoadScene} and
RGB--depth~\cite{NYU_Depth,2D-3D-S,SUN,ARKitScenes,DIODE}
datasets (source distribution in Fig.~\ref{fig:dataset}(c)).
\textbf{(2) QA generation.}
GPT-6 Astra~\cite{GPT6_Astra} generates candidate QA pairs from each
image pair and our question templates.
\textbf{(3) Human verification and labeling.}
We manually review every QA pair and discard those with ambiguous
wording, non-unique answers, or insufficient visual evidence.
Each retained question is labeled by which sensor holds the decisive
evidence, RGB, Auxiliary, or Either (examples in Fig.~\ref{fig:dataset}(a));
the other sensor may still give partial cues.
SensorVQA contains 9,389 RGB--thermal and 9,996
RGB--depth QA pairs from 3,518 and 2,931 image pairs, respectively,
split into 16,143 training and 3,242 test pairs.
As shown in Fig.~\ref{fig:dataset}(b), RGB--thermal questions cover
appearance, spatial relations, and actions, while RGB--depth questions
emphasize relative distance and depth ordering.
\section{Methodology}
\label{sec:method}

\subsection{Framework Overview}
\label{sec:framework_overview}

As illustrated in Fig.~\ref{fig:framework}, P2F takes an RGB
image, an auxiliary-sensor image, and a question as input.
For sample $i$, each image is encoded into $N_i$ visual tokens
after the vision-language projector.
\textbf{Cross-modal interaction}
(Sec.~\ref{sec:cross_modal_interaction}) exchanges complementary
information between the two token sequences while preserving
both streams.
\textbf{Cross-modal pruning} (Sec.~\ref{sec:selection}) then keeps
$K$ of the $2N_i$ visual tokens under a shared budget:
a visual quality head estimates token reliability before the
language model, a text relevance head evaluates each token's
relevance to the question after the first four language-model layers,
and coverage-aware selection combines the two scores into
\emph{global token selection across sensors and spatial locations}.
Only the selected tokens enter the remaining layers.

\subsection{Cross-Modal Interaction}
\label{sec:cross_modal_interaction}

Cross-modal interaction is commonly used to enrich visual
representations with complementary sensor evidence~\cite{Geminifusion,DualVision,zhang2023cmx,li2024stitchfusion}.
We apply it before pruning to
\textit{inform token selection with cross-modal context}:
each token is assessed with information from both sensors, and
a retained token can carry complementary cues from its counterpart
even when that counterpart is discarded.
We adapt the position-wise attention of GeminiFusion~\cite{Geminifusion}
and apply it in the final two visual Transformer blocks.
Since each token attends only to the two tokens at its position,
the added cost grows linearly with $N_i$.
Within each block, the interaction takes the self-attention outputs
of the two streams as input.
At each position, let $\mathbf{a}_m$ and $\mathbf{a}_n$ be the paired
self-attention outputs of modalities $m$ and $n$.
For the flow $n\rightarrow m$, each head forms a query $\mathbf{q}$
from $\mathbf{a}_m$ and key--value pairs $(\mathbf{k}_m,\mathbf{v}_m)$
and $(\mathbf{k}_n,\mathbf{v}_n)$ from both features, and attends over
these two slots with a logit correction $\gamma$ predicted from
$[\mathbf{a}_m;\mathbf{a}_n]$, which adjusts how much each token
borrows from its counterpart:
\begin{equation}
    \alpha=\sigma\!\left(\frac{\mathbf{q}^{\top}(\mathbf{k}_n-\mathbf{k}_m)}{\sqrt{d}}+\gamma\right),
    \label{eq:interaction_weight}
\end{equation}
where $d$ is the head width and $\sigma$ denotes the sigmoid.
Each head outputs $\mathbf{c}=(1-\alpha)\mathbf{v}_m+\alpha\mathbf{v}_n$;
the projected head outputs are added to the block residual of
modality $m$ at valid paired positions, and the reverse flow uses
separate parameters.
This interaction preserves both streams,
\textit{yielding $2N_i$ candidates for global token selection}.

\subsection{Cross-Modal Pruning}
\label{sec:selection}

Cross-modal pruning scores each of the $2N_i$ candidates by its visual
quality and question relevance, and keeps $K$ tokens across sensors
and locations under a shared budget.

\begin{figure}[t]
    \centering
    \includegraphics[width=\columnwidth]{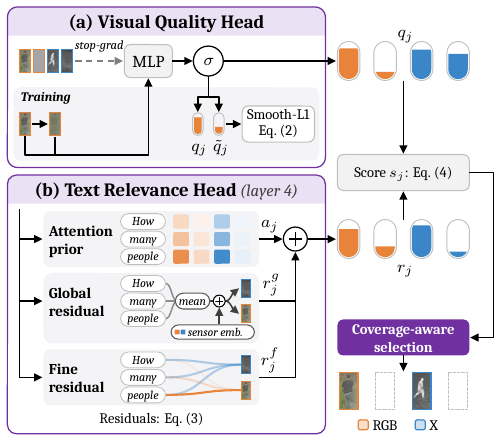}
    \vspace{-1.6em}
\caption{%
    \textbf{Cross-modal pruning.}
    (a)~The visual quality head estimates the reliability of
    pre-LLM tokens, supervised by paired original and
    degraded observations.
    (b)~The text relevance head scores each token from layer-4
    states by combining an attention prior with global and fine
    residuals, capturing associations with the whole question
    and individual words.
    The two scores are combined into $s_j$ for coverage-aware
    selection under a shared budget.}
    \label{fig:heads}
\end{figure}

\textbf{Visual quality head.}\label{sec:visual_quality}
Visual quality can vary across sensors and spatial locations.
We therefore estimate token-level visual quality to
\textit{allocate more of the shared token budget to reliable
observations and fewer tokens to degraded regions}.
Given a candidate visual token $\mathbf{z}_j$ before the
language model, a lightweight MLP $f_{\mathrm{q}}$
(Fig.~\ref{fig:heads}(a)) predicts its quality score
$q_j=\sigma\big(f_{\mathrm{q}}(\operatorname{sg}(\mathbf{z}_j))\big)\in(0,1)$,
where the stop-gradient $\operatorname{sg}$ keeps this branch from
altering the visual features used for answering the question.

We train the head on original observations and
synthetically degraded counterparts, obtained by
\textit{reducing contrast and adding noise} within a random local
region at varying severity.
For each original--degraded pair, we set a target quality gap
$\delta_j$ that increases with severity, so that
\textit{quality scores decrease as degradation grows}, and minimize
\begin{equation}
    \mathcal{L}_{\mathrm{quality}}
    = \mathbb{E}\!\left[
        \operatorname{SmoothL1}
        \left(q_j-\tilde{q}_j,\delta_j\right)
    \right],
    \label{eq:quality_loss}
\end{equation}
where $\tilde{q}_j$ is the quality score of the degraded
observation at the same position, and the expectation is over
tokens in the degraded region, whose random placement covers all
positions during training.
These scores complement question relevance in
global selection.

\textbf{Text relevance head.}\label{sec:relevance}
Token selection should also reflect \textit{modality--text relevance},
as different questions may require evidence from
different sensors.
We process all $2N_i$ candidates together with the question
through the first four language-model layers.
Let $\mathbf{h}_j$ and $\mathbf{t}_\ell$ denote the hidden states of
visual token $j$ and question token $\ell\in\{1,\dots,L_q\}$ entering
the fourth layer, and $\bar{A}_{\ell j}$ the fourth-layer attention
from $\ell$ to $j$, averaged over the half of heads with the
highest question-to-visual attention.

Following text-guided token pruning~\cite{SparseVLM}, we take the
question-to-visual attention $a_j=\frac{1}{L_q}\sum_\ell\bar{A}_{\ell j}$
as a relevance prior.
The text relevance head (Fig.~\ref{fig:heads}(b)) refines this
prior with two lightweight residual branches that capture
\textit{both overall question semantics and word-level cues}:
\begin{equation}
\begin{aligned}
  r_j^{g} &= \mathbf{w}_g^{\top}\,\mathrm{GELU}\big(
     W_g\mathbf{h}_j + U_g\bar{\mathbf{t}} + \mathbf{e}_{m(j)}\big),\\
  r_j^{f} &= \mathbf{w}_f^{\top}\,\mathrm{GELU}\Big(
     W_f\mathbf{h}_j + \textstyle\sum_{\ell}\beta_{j\ell}\,U_f\mathbf{t}_\ell\Big).
\end{aligned}
\label{eq:residuals}
\end{equation}
The global residual $r_j^{g}$ compares each token with the mean
question representation $\bar{\mathbf{t}}$, and the sensor embedding
$\mathbf{e}_{m(j)}$ lets it learn which sensor a question favors.
The fine residual $r_j^{f}$ lets each token attend to the question
words it matches, with
$\beta_{j\ell}=\mathrm{softmax}_{\ell}(\cos(W_f\mathbf{h}_j,U_f\mathbf{t}_\ell))$.
Both branches use zero-initialized output layers to learn
prior corrections.

\begin{table*}[t]
\centering
\small
\setlength{\tabcolsep}{3pt}
\renewcommand{\arraystretch}{1.0}
\setlength{\dashlinedash}{1.5pt}
\setlength{\dashlinegap}{1.5pt}
\setlength{\arrayrulewidth}{0.35pt}

\caption{
Multi-sensor VQA accuracy (\%).
\textbf{Mean}, the primary metric, averages the three question groups.
$N_i$ is the sample-dependent single-sensor token count, excluding text and padding;
the fixed budgets 48 and 144 equal $N_{\mathrm{ref}}/4$ with
$N_{\mathrm{ref}}=192$ (Qwen2.5-VL-3B) and 576 (LLaVA-OneVision-7B).
Bold marks the best result per column within each backbone.
Underlining marks the strongest fusion baseline at $N_i$, the reference for
P2F's Mean superscripts: the gain over it in points at $N_i$, and
P2F's Mean as a percentage of it at the fixed budget.
}
\label{tab:main_results}

\begin{tabularx}{\textwidth}{
    >{\centering\arraybackslash}p{0.022\textwidth}
    >{\centering\arraybackslash}p{0.058\textwidth}
    >{\raggedright\arraybackslash}p{0.138\textwidth}
    c
    *{3}{>{\centering\arraybackslash}X}
    >{\raggedright\arraybackslash}p{0.106\textwidth}
    *{3}{>{\centering\arraybackslash}X}
    >{\raggedright\arraybackslash}p{0.106\textwidth}
}
\toprule
& \multirow{2}{*}{Type}
& \multirow{2}{*}{Method}
& \multirow{2}{*}{Tokens}
& \multicolumn{4}{c}{\textbf{RGB--Thermal}}
& \multicolumn{4}{c}{\textbf{RGB--Depth}} \\
\cmidrule(lr){5-8}
\cmidrule(lr){9-12}
& & & &
RGB & Thermal & Either & \cellcolor{msMean}\textbf{Mean} $\uparrow$ &
RGB & Depth & Either & \cellcolor{msMean}\textbf{Mean} $\uparrow$ \\
\midrule
 & \multirow{2}{*}{Full} & Concatenation & $2N_i$ & 79.84 & 64.29 & 82.53 & \cellcolor{msMean}75.55 & 92.46 & 62.22 & 85.38 & \cellcolor{msMean}80.02 \\
 &  & Gemini~\cite{Geminifusion} & $2N_i$ & 80.37 & 65.79 & 83.35 & \cellcolor{msMean}76.50 & \textbf{92.68} & 72.48 & \textbf{88.93} & \cellcolor{msMean}84.70 \\
\cdashline{2-12}\noalign{\vskip 0.8pt}
 & \multirow{2}{*}{Single} & RGB-only & $N_i$ & 79.84 & 57.14 & 80.87 & \cellcolor{msMean}72.62 & 92.24 & 66.35 & 84.98 & \cellcolor{msMean}81.19 \\
 &  & Auxiliary-only & $N_i$ & 63.61 & 66.92 & 77.45 & \cellcolor{msMean}69.33 & 73.17 & 72.10 & 68.38 & \cellcolor{msMean}71.22 \\
\cdashline{2-12}\noalign{\vskip 0.8pt}
 & \multirow{4}{*}{Fusion} & GeminiFusion~\cite{Geminifusion} & $N_i$ & 80.37 & 66.54 & 82.88 & \cellcolor{msMean}76.60 & 91.80 & 73.83 & 86.96 & \cellcolor{msMean}\underline{84.19} \\
 &  & DualVision~\cite{DualVision} & $N_i$ & 81.68 & 59.77 & 80.40 & \cellcolor{msMean}73.95 & 92.24 & 73.06 & 86.96 & \cellcolor{msMean}84.08 \\
 &  & TokenFusion~\cite{TokenFusion} & $N_i$ & 78.27 & 68.42 & 81.94 & \cellcolor{msMean}76.21 & 89.80 & 65.00 & 85.77 & \cellcolor{msMean}80.19 \\
 &  & C2Former~\cite{C2Former} & $N_i$ & 79.58 & 68.80 & 83.00 & \cellcolor{msMean}\underline{77.13} & 91.57 & 69.80 & 85.77 & \cellcolor{msMean}82.38 \\
\cdashline{2-12}\noalign{\vskip 0.8pt}
\rowcolor{msOurs}
\cellcolor{white} &  & \textbf{P2F (Ours)} & $N_i$ & \textbf{82.46} & \textbf{70.68} & \textbf{84.53} & \cellcolor{msMeanOurs}\pfdelta{\textbf{79.22}}{+2.09} & 92.02 & \textbf{81.98} & 86.56 & \cellcolor{msMeanOurs}\pfdelta{\textbf{86.85}}{+2.66} \\
\rowcolor{msOurs}
\cellcolor{white}\multirow{-10}{*}{\rotatebox[origin=c]{90}{\textbf{Qwen2.5-VL-3B}~\cite{Qwen2.5}}} & \multirow{-2}{*}{Pruning} & \textbf{P2F (Ours)} & 48 & 79.84 & 68.42 & 83.71 & \cellcolor{msMeanOurs}\pfratio{77.32}{100.25} & 88.03 & 75.55 & 81.82 & \cellcolor{msMeanOurs}\pfratio{81.80}{97.16} \\
\midrule
 & \multirow{2}{*}{Full} & Concatenation & $2N_i$ & 84.82 & 81.20 & 87.84 & \cellcolor{msMean}84.62 & 96.67 & 68.17 & 88.93 & \cellcolor{msMean}84.59 \\
 &  & Gemini~\cite{Geminifusion} & $2N_i$ & \textbf{85.86} & 79.32 & 87.60 & \cellcolor{msMean}84.26 & \textbf{96.90} & 76.89 & \textbf{92.89} & \cellcolor{msMean}88.89 \\
\cdashline{2-12}\noalign{\vskip 0.8pt}
 & \multirow{2}{*}{Single} & RGB-only & $N_i$ & 84.03 & 68.05 & 85.60 & \cellcolor{msMean}79.22 & 96.45 & 69.99 & 85.77 & \cellcolor{msMean}84.07 \\
 &  & Auxiliary-only & $N_i$ & 71.20 & 78.57 & 84.42 & \cellcolor{msMean}78.06 & 75.39 & \textbf{83.03} & 76.28 & \cellcolor{msMean}78.23 \\
\cdashline{2-12}\noalign{\vskip 0.8pt}
 & \multirow{4}{*}{Fusion} & GeminiFusion~\cite{Geminifusion} & $N_i$ & 82.20 & 78.20 & 86.66 & \cellcolor{msMean}82.35 & 94.68 & 78.62 & 89.33 & \cellcolor{msMean}87.54 \\
 &  & DualVision~\cite{DualVision} & $N_i$ & 85.08 & 74.81 & \textbf{88.19} & \cellcolor{msMean}82.69 & 95.12 & 78.81 & 88.93 & \cellcolor{msMean}\underline{87.62} \\
 &  & TokenFusion~\cite{TokenFusion} & $N_i$ & 83.25 & 75.19 & 86.19 & \cellcolor{msMean}81.54 & 95.12 & 73.25 & 87.35 & \cellcolor{msMean}85.24 \\
 &  & C2Former~\cite{C2Former} & $N_i$ & 82.20 & 79.32 & 86.89 & \cellcolor{msMean}\underline{82.81} & 93.79 & 77.28 & 87.35 & \cellcolor{msMean}86.14 \\
\cdashline{2-12}\noalign{\vskip 0.8pt}
\rowcolor{msOurs}
\cellcolor{white} &  & \textbf{P2F (Ours)} & $N_i$ & 85.60 & \textbf{82.71} & 87.37 & \cellcolor{msMeanOurs}\pfdelta{\textbf{85.23}}{+2.42} & 96.01 & 79.10 & 92.09 & \cellcolor{msMeanOurs}\pfdelta{\textbf{89.07}}{+1.45} \\
\rowcolor{msOurs}
\cellcolor{white}\multirow{-10}{*}{\rotatebox[origin=c]{90}{\textbf{LLaVA-OneVision-7B}~\cite{LLava}}} & \multirow{-2}{*}{Pruning} & \textbf{P2F (Ours)} & 144 & 83.25 & 80.08 & 86.89 & \cellcolor{msMeanOurs}\pfratio{83.41}{100.72} & 92.24 & 75.36 & 91.30 & \cellcolor{msMeanOurs}\pfratio{86.30}{98.49} \\
\bottomrule
\end{tabularx}
\end{table*}

\textbf{Selection score.}
We combine question relevance with the visual quality $q_j$
into the relevance and selection scores
\begin{equation}
  r_j = \log a_j + r_j^{g} + r_j^{f}, \qquad
  s_j = r_j + \lambda\log q_j,
  \label{eq:question_relevance}
\end{equation}
where $\lambda$ weights visual quality against question relevance.
Equivalently, $e^{s_j}=a_j\,e^{r_j^{g}+r_j^{f}}\,q_j^{\lambda}$
reweights the prior $a_j$ by the residuals and discounts degraded inputs.

\textbf{Coverage-aware selection.}
Ranking by $s_j$ alone can keep tokens that support the same question
words, such as the two tokens at a location, so we greedily reward newly
covered words, naturally deduplicating across sensors.
With $\hat{A}_{\ell j}=\bar{A}_{\ell j}/\max_u\bar{A}_{\ell u}$ and
coverage $c_\ell(\mathcal{S})=\max_{u\in\mathcal{S}}\hat{A}_{\ell u}$
($c_\ell(\varnothing)=0$), the coverage gain of token $j$ is
\begin{equation}
  \Delta_j(\mathcal{S}) = \frac{1}{L_q}\sum_{\ell}
  \max\big(\hat{A}_{\ell j}-c_\ell(\mathcal{S}),\,0\big),
  \label{eq:coverage_gain}
\end{equation}
and step $k=1,\dots,K$ selects
\begin{equation}
  j_k = \operatorname*{arg\,max}_{j\notin\mathcal{S}_{k-1}}
  \big[s_j+\lambda_c\,\Delta_j(\mathcal{S}_{k-1})\big],
  \label{eq:coverage_selection}
\end{equation}
with weight $\lambda_c$ and $\mathcal{S}_k=\mathcal{S}_{k-1}\cup\{j_k\}$.
Both sensors share the budget $K$ without
per-modality quotas, so a location may keep zero, one, or both tokens.
The selected layer-4 outputs $\mathbf{o}_j$ enter layers $5$--$L$
at their original positions.

Since selection is discrete, we train the residual branches from
the answer loss with a straight-through estimator~\cite{bengio2013estimating}.
At step $k$, let $\pi_{kj}$ be the softmax of the bracketed scores in
Eq.~\eqref{eq:coverage_selection} over unselected tokens; the selected
token is passed on as
$\mathbf{o}_{j_k}+\sum_{j\notin\mathcal{S}_{k-1}}\big(\pi_{kj}-\operatorname{sg}(\pi_{kj})\big)\operatorname{sg}(\mathbf{o}_j)$,
which equals $\mathbf{o}_{j_k}$ in the forward pass but propagates
gradients only to $r_j^{g}$ and $r_j^{f}$.
The overall objective is
$\mathcal{L}=\mathcal{L}_{\mathrm{QA}}+\lambda_{\mathrm{aux}}\mathcal{L}_{\mathrm{quality}}$.
\section{Experiments}
\label{sec:experiments}

\subsection{Experimental Setup}
\label{sec:setup}

\textbf{Datasets and metrics.}
We evaluate on the RGB--thermal and RGB--depth test splits of
SensorVQA (Sec.~\ref{sec:sensorvqa}).
Since all questions are yes/no or multiple-choice, accuracy is computed
by exact answer matching, without text-similarity
metrics or model-based judgment.
We report accuracy for the RGB, Auxiliary, and Either question groups
and use their average, \textbf{Mean}, as the primary metric.
Zero-shot transfer is evaluated on
DV-500\textsuperscript{T}~\cite{DualVision} and
SpatialBench\textsuperscript{D}~\cite{SpatialBench} with the
RGB--thermal and RGB--depth models, respectively.

\textbf{Models and baselines.}
We build P2F on Qwen2.5-VL-3B~\cite{Qwen2.5} and further evaluate it
on LLaVA-OneVision-7B~\cite{LLava} and Qwen3-VL-8B~\cite{Qwen3},
covering different backbones and model scales.
We compare against full-token, single-sensor, position-wise fusion,
and visual token compression baselines on the same backbone,
introduced with their results.

\textbf{Implementation details.}
The RGB and auxiliary images are encoded by two streams of the
backbone's vision encoder with a shared projector.
We fine-tune the last two blocks of the auxiliary stream, the projector,
the interaction modules, and the scoring heads, and apply
LoRA~\cite{hu2022lora} to the query and value projections of the
frozen language model; the RGB encoder also stays frozen.
All models, including the baselines, are trained on the same data
with AdamW~\cite{loshchilov2019decoupled} and a cosine schedule on one
NVIDIA RTX PRO 6000 GPU.

\subsection{Main Results}
\label{sec:main_results}

Tab.~\ref{tab:main_results} compares P2F with three groups of
baselines, and Tab.~\ref{tab:qwen3_thermal} reports
Qwen3-VL-8B on RGB--thermal.
\emph{Full-token models} keep all valid tokens from both sensors:
Concatenation feeds both sequences directly, and Gemini applies
the exchange of GeminiFusion~\cite{Geminifusion} without merging the
streams.
\emph{Single-sensor models} use only one image, and
\emph{position-wise fusion methods} merge spatially corresponding
tokens.
Budgets count valid visual tokens: with $N_i$ per image, single-sensor
and fusion models use $N_i$ tokens and full-token models use $2N_i$.
We evaluate P2F at the same budget $K=N_i$, applied after the fourth
layer (Sec.~\ref{sec:relevance}), and at a fixed budget
$K=N_{\mathrm{ref}}/4$.

\begin{table}[t]
\centering
\footnotesize
\setlength{\tabcolsep}{1.3pt}
\renewcommand{\arraystretch}{1.0}
\setlength{\dashlinedash}{1.5pt}
\setlength{\dashlinegap}{1.5pt}
\setlength{\arrayrulewidth}{0.35pt}

\newcommand{\qwenmean}[2]{%
    \makebox[2.7em][r]{#1}%
    \makebox[3.0em][l]{%
        \textsuperscript{\textcolor{msAccent}{\ensuremath{#2}}}}%
}

\caption{
Qwen3-VL-8B results on RGB--thermal (\%).
Notation follows Tab.~\ref{tab:main_results};
the fixed budget is $48=N_{\mathrm{ref}}/4$ ($N_{\mathrm{ref}}=192$).
}
\label{tab:qwen3_thermal}

\begin{tabularx}{\linewidth}{
    >{\centering\arraybackslash}p{0.045\linewidth}
    >{\raggedright\arraybackslash}p{0.27\linewidth}
    c
    >{\hsize=0.82\hsize
      \linewidth=\hsize
      \centering\arraybackslash}X
    >{\hsize=1.22\hsize
      \linewidth=\hsize
      \centering\arraybackslash}X
    >{\hsize=0.96\hsize
      \linewidth=\hsize
      \centering\arraybackslash}X
    >{\centering\arraybackslash}p{0.21\linewidth}
}
\toprule

& Method & Tokens & RGB & Thermal & Either
& \cellcolor{msMean}\textbf{Mean} $\uparrow$ \\

\midrule

& RGB-only
& $N_i$
& 86.39 & 77.07 & 90.55
& \cellcolor{msMean}\qwenmean{84.67}{} \\

& Thermal-only
& $N_i$
& 73.56 & 83.08 & 88.08
& \cellcolor{msMean}\qwenmean{81.57}{} \\

& GeminiFusion~\cite{Geminifusion}
& $N_i$
& 88.48 & 77.82 & 91.97
& \cellcolor{msMean}\qwenmean{86.09}{} \\

& DualVision~\cite{DualVision}
& $N_i$
& 87.70 & 77.44 & 91.15
& \cellcolor{msMean}\qwenmean{85.43}{} \\

& TokenFusion~\cite{TokenFusion}
& $N_i$
& 85.60 & 75.56 & 90.67
& \cellcolor{msMean}\qwenmean{83.95}{} \\

& C2Former~\cite{C2Former}
& $N_i$
& 86.13 & 81.58 & \textbf{92.21}
& \cellcolor{msMean}\qwenmean{\underline{86.64}}{} \\

\rowcolor{msOurs}
\cellcolor{white}
& \textbf{P2F (Ours)}
& $N_i$
& \textbf{88.74} & \textbf{86.47} & 91.85
& \cellcolor{msMeanOurs}
  \qwenmean{\textbf{89.02}}{+2.38} \\

\rowcolor{msOurs}
\cellcolor{white}\multirow{-8}{*}{\rotatebox[origin=c]{90}{\textbf{Qwen3-VL-8B}~\cite{Qwen3}}}
& \textbf{P2F (Ours)}
& 48
& 84.03 & 83.46 & 88.78
& \cellcolor{msMeanOurs}
  \qwenmean{85.42}{98.59\%} \\

\bottomrule
\end{tabularx}
\end{table}

\textbf{Comparison with fusion methods.}
At the same budget $K=N_i$, P2F achieves the best Mean on all
backbones and sensor pairs, improving over the strongest fusion
baseline by 1.45--2.66 points.
The gains are typically largest on questions that require the
auxiliary sensor, \eg, 8.15 points on depth questions with
Qwen2.5-VL-3B.
On such questions, fusion methods can even fall below the
auxiliary-only model: with Qwen3-VL-8B, all four score below the
thermal-only model (83.08\%), whereas P2F reaches 86.47\%.
Merging forces auxiliary cues to share tokens with RGB appearance;
P2F instead keeps auxiliary tokens when the question needs them,
while remaining competitive on RGB questions.

\textbf{Full-token models and reduced budgets.}
With half as many retained visual tokens, P2F also outperforms both
full-token models in Mean on all four settings of
Tab.~\ref{tab:main_results}, including Gemini, which performs a
similar cross-modal exchange but keeps all $2N_i$ tokens (+2.72 and
+2.15 points with Qwen2.5-VL-3B).
The full-token models mostly trail the strongest fusion
baseline with Qwen2.5-VL-3B but mostly lead it with
LLaVA-OneVision-7B, so the benefit of keeping all tokens depends on
the backbone.
At $K=N_{\mathrm{ref}}/4$, P2F reaches 97.16--100.72\% of the
strongest $N_i$-token fusion baseline's Mean across backbones and
exceeds it with Qwen2.5-VL-3B and LLaVA-OneVision-7B on RGB--thermal.

\begin{table}[t]
\centering
\footnotesize
\setlength{\tabcolsep}{4pt}
\renewcommand{\arraystretch}{1.0}
\setlength{\dashlinedash}{1.5pt}
\setlength{\dashlinegap}{1.5pt}
\setlength{\arrayrulewidth}{0.35pt}

\newcommand{\genacc}[3]{%
    \makebox[2.4em][r]{#2}%
    \makebox[#1][l]{%
        \textsuperscript{\textcolor{msAccent}{\ensuremath{#3}}}}%
}
\newcommand{\dvacc}{\genacc{2.9em}}
\newcommand{\sbacc}{\genacc{3.4em}}

\caption{
Zero-shot generalization (\%).
Qwen2.5-VL-3B models trained on the RGB--thermal and RGB--depth splits
are tested on DV-500 and SpatialBench, respectively.
Notation follows Tab.~\ref{tab:main_results}.
}
\label{tab:generalization}

\begin{tabularx}{\linewidth}{
    l
    >{\centering\arraybackslash}X
    l
    l
}
\toprule
Method & Tokens & DV-500\textsuperscript{T} & SpatialBench\textsuperscript{D} \\
\midrule
GeminiFusion~\cite{Geminifusion} & $N_i$
& \dvacc{90.00}{} & \sbacc{60.34}{} \\
DualVision~\cite{DualVision} & $N_i$
& \dvacc{\underline{90.60}}{} & \sbacc{\underline{60.92}}{} \\
TokenFusion~\cite{TokenFusion} & $N_i$
& \dvacc{89.80}{} & \sbacc{55.17}{} \\
C2Former~\cite{C2Former} & $N_i$
& \dvacc{90.20}{} & \sbacc{59.20}{} \\
\cdashline{1-4}\noalign{\vskip 1.5pt}
\rowcolor{msOurs}
\textbf{P2F (Ours)} & $N_i$
& \dvacc{\textbf{92.20}}{+1.60} & \sbacc{\textbf{63.79}}{+2.87} \\
\rowcolor{msOurs}
\textbf{P2F (Ours)} & 48
& \dvacc{90.20}{99.56\%} & \sbacc{62.64}{102.82\%} \\
\bottomrule
\end{tabularx}
\end{table}

\textbf{Generalization to external benchmarks.}
On DV-500 and SpatialBench (Tab.~\ref{tab:generalization}), P2F
beats all fusion methods at the same budget, exceeding the
strongest by 1.60 and 2.87 points, respectively.
With only 48 tokens, it still outperforms every fusion method on
SpatialBench and remains comparable on DV-500, where fusion
methods score 89.80--90.60\%.

\begin{p2fbox}
\textbf{Takeaway  1.} Selecting tokens beats merging
them: at the same budget, P2F outperforms position-wise fusion on every
backbone, sensor pair, and benchmark, especially on
auxiliary-sensor questions, and even surpasses keeping all
$2N_i$ tokens.
\end{p2fbox}

\begin{figure*}[t]
    \centering
    \begin{minipage}[b]{0.50\textwidth}
        \centering
        \begin{minipage}[b]{0.48\linewidth}
            \centering\captionsetup{justification=raggedright,singlelinecheck=false}
            \includegraphics[width=\linewidth]{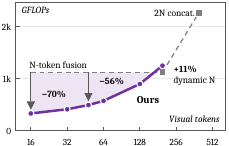}
\captionof{figure}{\textbf{Compute vs.\ visual tokens.} Ours saves up to 70\% GFLOPs over $N$-token fusion.}
            \label{fig:compute}
        \end{minipage}\hfill
        \begin{minipage}[b]{0.48\linewidth}
            \centering\captionsetup{justification=raggedright,singlelinecheck=false}
            \includegraphics[width=\linewidth]{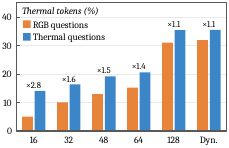}
            \captionof{figure}{\textbf{Thermal-token share.} Thermal questions keep up to $2.8\times$ more thermal tokens.}
            \label{fig:share}
        \end{minipage}
        \par\vspace{2.0pt}
        \includegraphics[width=\linewidth]{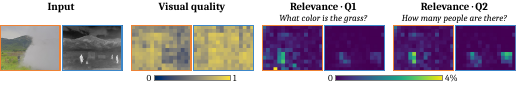}
        \captionof{figure}{\textbf{Token scores for one smoke scene} (orange: RGB, blue: thermal). Visual quality depends on the scene and is identical for both questions, whereas text relevance follows the question.}
        \label{fig:scores}
    \end{minipage}\hfill
    \begin{minipage}[b]{0.48\textwidth}
        \centering
        \includegraphics[width=\linewidth]{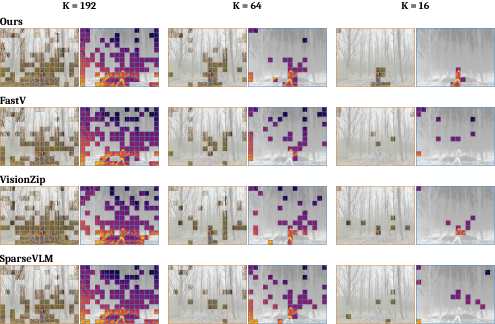}
        \captionof{figure}{\textbf{Retained tokens of four pruning methods} at $K{=}192$, 64 and 16 for ``What color is the cap worn by the large foreground pedestrian?''. Ours contracts onto the queried pedestrian in both sensors as $K$ shrinks.}
        \label{fig:pruning}
    \end{minipage}
\end{figure*}

\subsection{Token Budget Analysis}
\label{sec:budget}

\begin{table}[t]
\centering
\footnotesize
\setlength{\tabcolsep}{2pt}
\renewcommand{\arraystretch}{1.08}

\newcommand{\budgetrel}[1]{%
    {\scriptsize\textcolor{msAccent}{#1\%}}%
}

\caption{
Token-budget ablation of P2F with Qwen2.5-VL-3B~\cite{Qwen2.5} (\%).
Ratios are relative to $N_{\mathrm{ref}}=192$, and Rel. gives Mean as a
percentage of the $N_i$ result.
Bold marks the best result in each row.
}
\label{tab:token_budget}

\begin{tabularx}{\linewidth}{
    >{\centering\arraybackslash}p{0.045\linewidth}
    >{\centering\arraybackslash}p{0.14\linewidth}
    >{\columncolor{msOurs}
      \centering\arraybackslash}X
    *{5}{>{\centering\arraybackslash}X}
}
\toprule

& \textbf{Tokens}
& $N_i$ & 128 & 64 & 48 & 32 & 16 \\

& Ratio
& $1/1$ & $2/3$ & $1/3$ & $1/4$ & $1/6$ & $1/12$ \\

\midrule

& RGB
& \textbf{82.46}
& 80.63 & 80.37 & 79.84 & 78.80 & 79.06 \\

& Thermal
& \textbf{70.68}
& 69.55 & 69.17 & 68.42 & 68.05 & 68.05 \\

& Either
& \textbf{84.53}
& 84.06 & 82.88 & 83.71 & 81.35 & 79.93 \\

\rowcolor{msMean}
\cellcolor{white}
& \textbf{Mean} $\uparrow$
& \cellcolor{msMeanOurs}\textbf{79.22}
& 78.08 & 77.47 & 77.32 & 76.06 & 75.68 \\

\multirow{-5}{*}{\rotatebox[origin=c]{90}{\textbf{RGB--Thermal}}}
& Rel.
& \budgetrel{100.00}
& \budgetrel{98.56}
& \budgetrel{97.79}
& \budgetrel{97.60}
& \budgetrel{96.01}
& \budgetrel{95.53} \\

\midrule

& RGB
& 92.02
& \textbf{92.24}
& 89.14 & 88.03 & 86.25 & 83.59 \\

& Depth
& \textbf{81.98}
& 78.04 & 75.46 & 75.55 & 75.65 & 67.98 \\

& Either
& 86.56
& \textbf{86.96}
& 84.19 & 81.82 & 79.45 & 75.49 \\

\rowcolor{msMean}
\cellcolor{white}
& \textbf{Mean} $\uparrow$
& \cellcolor{msMeanOurs}\textbf{86.85}
& 85.75 & 82.93 & 81.80 & 80.45 & 75.69 \\

\multirow{-5}{*}{\rotatebox[origin=c]{90}{\textbf{RGB--Depth}}}
& Rel.
& \budgetrel{100.00}
& \budgetrel{98.73}
& \budgetrel{95.49}
& \budgetrel{94.19}
& \budgetrel{92.63}
& \budgetrel{87.15} \\

\bottomrule
\end{tabularx}
\end{table}

As the budget shrinks from $N_i$ to 16 tokens
(Tab.~\ref{tab:token_budget}), accuracy degrades gracefully: P2F keeps over 98\% of its $N_i$ Mean
with 128 tokens on both sensor pairs, and 97.60\% and 95.53\% with 48
and 16 tokens on RGB--thermal.
RGB--depth is more sensitive (94.19\% and 87.15\%), likely due to lower
redundancy between the sensors: thermal shares much of the scene
structure captured by RGB, so a retained token can partly substitute
for its discarded counterpart, whereas depth encodes geometry absent
from RGB appearance.
Accordingly, RGB--depth accuracy drops more in all three question
groups, not only for depth questions.

\textbf{Computation.}
Fig.~\ref{fig:compute} reports the analytical decoder computation per
sample, counting visual tokens (excluding padding) and their
interaction with text but not text-only computation.
Since the first four layers process all $2N_i$ candidates, P2F with
$K=N_i$ costs 11\% more than $N_i$-token fusion.
Beyond the fourth layer, however, only $K$ visual tokens remain, so the
cost drops quickly with the budget.
At 48 tokens, P2F matches the RGB--thermal accuracy of the strongest
$N_i$-token fusion baseline (Tab.~\ref{tab:main_results}) with 56\%
fewer GFLOPs, and the reduction reaches 70\% at 16 tokens.

\textbf{Adaptive modality allocation.}
Fig.~\ref{fig:share} compares the share of retained thermal tokens for
RGB and thermal questions.
Thermal questions always retain more thermal tokens, and the gap widens
from $1.1\times$ at 128 tokens to $2.8\times$ at 16 tokens: a generous
budget keeps informative tokens from both sensors, whereas a tight
budget forces a trade-off decided by the question.
As Fig.~\ref{fig:scores} shows for a smoke scene, text relevance
focuses on the RGB grass for a color question but on the thermal
pedestrians for a counting question.

\begin{p2fbox}
\textbf{Takeaway 2.} P2F degrades gracefully under tight budgets: with
48 tokens, it matches the strongest $N_i$-token fusion baseline on
RGB--thermal with 56\% fewer GFLOPs, and it shifts its allocation
toward the sensor each question needs.
\end{p2fbox}

\subsection{Comparison with Token Compression}
\label{sec:compression}

\begin{table}[t]
\centering
\footnotesize
\setlength{\tabcolsep}{1.8pt}
\renewcommand{\arraystretch}{1.04}
\setlength{\dashlinedash}{1.5pt}
\setlength{\dashlinegap}{1.5pt}
\setlength{\arrayrulewidth}{0.35pt}

\caption{
Comparison with visual token compression methods on RGB--thermal (Mean, \%).
FT denotes fine-tuning with compression enabled.
Gain is the margin over the underlined baseline.
}
\label{tab:pruning_comparison}

\begin{tabularx}{\linewidth}{
    >{\centering\arraybackslash}p{0.045\linewidth}
    >{\raggedright\arraybackslash}p{0.23\linewidth}
    c
    *{6}{>{\centering\arraybackslash}X}
}
\toprule

& \multirow{2}{*}{Method}
& \multirow{2}{*}{FT}
& \multicolumn{6}{c}{\textbf{Retained visual tokens}} \\

\cmidrule(lr){4-9}

& & & $N_i$ & 128 & 64 & 48 & 32 & 16 \\

\midrule

& \multirow{2}{*}{FastV~\cite{FastV}}
& $\times$
& 73.64 & 71.78 & 63.53 & 60.04 & 57.95 & 52.36 \\

& & $\checkmark$
& \underline{77.64} & 75.79 & 69.53 & 68.63 & 67.42 & 62.28 \\

\cdashline{2-9}\noalign{\vskip 1pt}

& \multirow{2}{*}{VisionZip~\cite{VisionZip}}
& $\times$
& 74.64 & 73.87 & 71.35 & 69.90 & 67.07 & 64.47 \\

& & $\checkmark$
& 77.01 & 75.55 & \underline{74.96} & \underline{73.22} & \underline{73.16} & 71.09 \\

\cdashline{2-9}\noalign{\vskip 1pt}

& \multirow{2}{*}{SparseVLM~\cite{SparseVLM}}
& $\times$
& 75.37 & 74.19 & 70.64 & 69.53 & 67.77 & 63.50 \\

& & $\checkmark$
& 76.87 & \underline{75.84} & 73.19 & 72.15 & 72.73 & \underline{71.10} \\

\cdashline{2-9}\noalign{\vskip 1pt}

\rowcolor{msOurs}
\cellcolor{white}
& \textbf{P2F (Ours)}
& $\checkmark$
& \textbf{79.22} & \textbf{78.08} & \textbf{77.47}
& \textbf{77.32} & \textbf{76.06} & \textbf{75.68} \\

\rowcolor{msOurs}
\cellcolor{white}\multirow{-8}{*}{\rotatebox[origin=c]{90}{\textbf{Qwen2.5-VL-3B}~\cite{Qwen2.5}}}
& \textit{Gain}
&
& \textcolor{msAccent}{+1.58}
& \textcolor{msAccent}{+2.24}
& \textcolor{msAccent}{+2.51}
& \textcolor{msAccent}{+4.10}
& \textcolor{msAccent}{+2.90}
& \textcolor{msAccent}{+4.58} \\

\bottomrule
\end{tabularx}
\end{table}

Tab.~\ref{tab:pruning_comparison} compares P2F with general visual
token compression methods (Sec.~\ref{sec:related}) under the same
budgets: FastV~\cite{FastV} and SparseVLM~\cite{SparseVLM}, which prune
inside the language model, and VisionZip~\cite{VisionZip}, which
selects tokens before it.
Each is applied to the full-token model trained with all $2N_i$ tokens
and selects from both sensors, either directly at inference or after
fine-tuning with compression enabled (FT).
Although fine-tuning substantially improves these methods, P2F
outperforms every variant at every budget, with larger margins under
tight budgets: 1.58 points at $N_i$ but 4.10 and 4.58 points at 48 and
16 tokens.
With only 16 tokens, P2F (75.68\%) even surpasses all baselines with 64
tokens (at most 74.96\%).
These methods score tokens without modeling the sensors, so they
cannot tell which sensor a question requires or whether an observation
is degraded.
In Fig.~\ref{fig:pruning}, as the budget shrinks from 192 to 16
tokens, P2F contracts onto the queried pedestrian in both sensors,
whereas the baselines still retain scattered background tokens.

\subsection{Ablation Study}
\label{sec:ablation}

\begin{table}[t]
\centering
\footnotesize
\setlength{\tabcolsep}{2.5pt}
\renewcommand{\arraystretch}{1.04}

\caption{
Component ablation of P2F with Qwen2.5-VL-3B on RGB--thermal (Mean, \%).
Shading denotes the full model; bold marks the best result.
}
\label{tab:component_ablation}

\begin{tabularx}{\linewidth}{
    cccc *{3}{>{\centering\arraybackslash}X}
}
\toprule

\multicolumn{4}{c}{\textbf{Components}}
& \multicolumn{3}{c}{\textbf{Retained visual tokens}} \\

\cmidrule(lr){1-4}
\cmidrule(lr){5-7}

Interaction & Relevance & Quality & Coverage
& $N_i$ & 48 & 16 \\

\midrule

\rowcolor{msOurs}
$\checkmark$ & $\checkmark$ & $\checkmark$ & $\checkmark$
& \textbf{79.22} & \textbf{77.32} & \textbf{75.68} \\

$\times$ & $\checkmark$ & $\checkmark$ & $\checkmark$
& 78.03 & 76.06 & 73.13 \\

$\checkmark$ & $\times$ & $\checkmark$ & $\checkmark$
& 78.52 & 72.90 & 68.49 \\

$\checkmark$ & $\checkmark$ & $\times$ & $\checkmark$
& 78.46 & 75.97 & 74.54 \\

$\checkmark$ & $\checkmark$ & $\checkmark$ & $\times$
& 78.72 & 75.87 & 73.97 \\

\bottomrule
\end{tabularx}
\vspace{-4pt}
\end{table}

Tab.~\ref{tab:component_ablation} removes each component of P2F on
RGB--thermal: without interaction, the model is retrained without the
exchange in Sec.~\ref{sec:cross_modal_interaction}; without text
relevance, tokens are ranked by visual quality alone, though the question
still enters the language model; without visual quality, the
quality score and its loss are removed.
Each removal lowers Mean at every budget, more so at 48 and 16 tokens.
Text relevance matters most, increasingly so as the budget shrinks
(0.70 points at $N_i$ but 7.19 at 16 tokens), since a tight
budget requires knowing which sensor and locations the question needs.
Interaction yields the largest gain at $N_i$ (1.19 points) and still
matters at 16 tokens (2.55 points), where retained tokens carry
cues from discarded counterparts.
Removing visual quality lowers Mean by 0.76--1.35 points: although
heavily degraded tokens, such as the smoke-covered RGB region in
Fig.~\ref{fig:scores}, already match the question poorly, visual quality
adds a question-independent reliability estimate.
Replacing coverage-aware selection with top-$K$ ranking lowers
Mean by 0.50--1.71 points, increasingly as the budget shrinks, since part of the budget goes to redundant tokens.

\begin{p2fbox}
\textbf{Takeaway 3.} Modeling the two sensors pays off most under tight
budgets: P2F outperforms general token compression at every budget,
beating all baselines at 64 tokens with only 16, and each of its
components matters more there, with question relevance contributing most.
\end{p2fbox}
\section{Conclusion and Future Work}
\label{sec:conclusion}

We formulated multi-sensor fusion for vision-language models as a
token pruning problem and introduced P2F, which selects tokens jointly
across sensors under a shared budget, guided by question relevance and
visual quality, so that each location keeps zero, one, or both of its
tokens.
At matched budgets, P2F outperforms position-wise fusion on SensorVQA,
our human-verified benchmark with question-level modality-dependence labels, and on
two existing benchmarks without fine-tuning, and it surpasses general
token compression at all tested budgets, by a larger margin as the
budget tightens.
\textbf{In future work}, we will extend the shared budget to more sensors,
including those without pixel alignment such as \mbox{LiDAR}, and to video,
where tokens can also be pruned across frames.
We will also explore predicting the budget for each question instead of
fixing it in advance, and evaluate P2F under real sensor failures.

\begin{p2fbox}
\textbf{Supplementary material} (after the references) includes:\\
\hspace*{1em}(\ref{sec:supp_data})~details of SensorVQA, with statistics and QA examples;\\
\hspace*{1em}(\ref{sec:supp_impl})~implementation details of P2F and the baselines;\\
\hspace*{1em}(\ref{sec:supp_ablation})~additional ablations of the model components;\\
\hspace*{1em}(\ref{sec:supp_vis})~more qualitative results.
\end{p2fbox}

\section*{LLM Usage Statement}

Claude (Anthropic) was used to edit and refine author-written text,
including the related work and citations, and author-made figures.
GPT-6 Astra~\cite{GPT6_Astra} generated candidate question--answer pairs
for SensorVQA, all verified by human reviewers (Sec.~\ref{sec:sensorvqa}),
and Codex (OpenAI) assisted with parts of the implementation code, which the
authors reviewed and tested.
No LLM was used for experiment design, execution, or analysis, or for
research ideas, claims, or conclusions.

\par
\balance
{
    \small
    \bibliographystyle{ieeenat_fullname}
    \bibliography{main}
}

\clearpage
\clearpage
\onecolumn
\ifdefined\suppstandalone\setcounter{page}{1}\fi

\begin{center}
  {\Large\textbf{Supplementary Material}\par}
\end{center}
\vspace{0.1em}
\noindent This supplement continues the main paper. Figures, tables, and equations numbered with ``S'' are in this supplement; all other numbers refer to the main paper.
\vspace{0.8em}

\setcounter{section}{0}
\renewcommand{\thesection}{\Alph{section}}
\renewcommand{\theHsection}{supp.\Alph{section}}
\setcounter{figure}{0}
\renewcommand{\thefigure}{S\arabic{figure}}
\renewcommand{\theHfigure}{supp.\arabic{figure}}
\setcounter{table}{0}
\renewcommand{\thetable}{S\arabic{table}}
\renewcommand{\theHtable}{supp.\arabic{table}}
\setcounter{equation}{0}
\renewcommand{\theequation}{S\arabic{equation}}
\renewcommand{\theHequation}{supp.\arabic{equation}}
\makeatletter
\@ifundefined{c@algorithm}{}{%
  \setcounter{algorithm}{0}%
  \renewcommand{\thealgorithm}{S\arabic{algorithm}}%
  \def\theHalgorithm{supp.\arabic{algorithm}}}
\makeatother

\setcounter{topnumber}{3}
\setcounter{bottomnumber}{1}
\setcounter{totalnumber}{4}
\renewcommand{\topfraction}{0.9}
\renewcommand{\bottomfraction}{0.5}
\renewcommand{\textfraction}{0.1}
\renewcommand{\floatpagefraction}{0.75}
\makeatletter
\setlength{\@fptop}{0pt}
\setlength{\@fpbot}{0pt plus 1fil}
\makeatother

\newcommand{\suppdots}{\leaders\hbox to 0.9em{\hss\textcolor{black!35}{.}\hss}\hfill}
\newcommand{\suppsec}[2]{%
  \par\noindent\hyperref[#1]{%
    \makebox[1.3em][l]{\textbf{\textcolor{msAccent}{\ref*{#1}}}}%
    \textcolor{black}{\textbf{#2}}}\suppdots
  \hyperref[#1]{\textcolor{black}{\pageref*{#1}}}\par\vspace{1pt}}
\newcommand{\suppsub}[2]{%
  \par\noindent\hspace{1.3em}\hyperref[#1]{%
    \makebox[2.0em][l]{\textcolor{msAccent}{\ref*{#1}}}\textcolor{black}{#2}}%
  \suppdots\hyperref[#1]{\textcolor{black}{\pageref*{#1}}}\par\vspace{1pt}}

\begin{tcolorbox}[
    width=\linewidth, colback=p2fLightPurple, colframe=p2fPurpleBorder,
    boxrule=0.6pt, sharp corners, left=12pt, right=12pt, top=7pt,
    bottom=7pt, fontupper=\small]
  {\normalsize\textbf{\textcolor{msAccent}{Contents}}\par}
  \vspace{4pt}
  \noindent
  \begin{minipage}[t]{0.475\linewidth}
  \suppsec{sec:supp_data}{SensorVQA Benchmark Details}
  \suppsub{sec:supp_sources}{Image Sources and Preprocessing}
  \suppsub{sec:supp_annotation}{QA Generation, Verification, and Labels}
  \suppsub{sec:supp_examples}{Statistics and QA Examples}
  \vspace{4pt}
  \suppsec{sec:supp_impl}{Implementation Details}
  \suppsub{sec:supp_impl_p2f}{Training P2F and Its Scoring Heads}
  \suppsub{sec:supp_impl_baselines}{Baselines under Matched Budgets}
  \end{minipage}\hfill
  \begin{minipage}[t]{0.475\linewidth}
  \suppsec{sec:supp_ablation}{Additional Ablations of P2F Components}
  \suppsub{sec:supp_abl_relevance}{Terms of the Text Relevance Score}
  \suppsub{sec:supp_abl_lambda}{Weight of Visual Quality}
  \vspace{4pt}
  \suppsec{sec:supp_vis}{Qualitative Results of Token Selection}
  \suppsub{sec:supp_vis_quality}{Visual Quality under Input Corruption}
  \suppsub{sec:supp_vis_relevance}{Text Relevance across Questions}
  \suppsub{sec:supp_vis_pruning}{Comparison with Token Compression}
  \end{minipage}
\end{tcolorbox}
\vspace{0.6em}

\section{SensorVQA Benchmark Details}
\label{sec:supp_data}
\subsection{Image Sources and Preprocessing}
\label{sec:supp_sources}

SensorVQA draws paired images from six public RGB--thermal datasets and
five public RGB--depth datasets.
Tab.~\ref{tab:supp_sources} lists, for each source, the image
resolution, the number of image pairs, and the number of QA pairs in each
split, complementing the source shares in Fig.~\ref{fig:dataset}(c) of
the main paper.
Every source contributes to both splits in similar proportions: its share
of the training and of the test QA pairs differs by at most 1.5 points.

\begin{table}[h]
\centering
\footnotesize
\setlength{\tabcolsep}{3pt}
\renewcommand{\arraystretch}{1.1}
\setlength{\dashlinedash}{1.5pt}
\setlength{\dashlinegap}{1.5pt}
\caption{\textbf{Source datasets of SensorVQA.}
Pairs is the number of image pairs; Train, Test, and Total count QA
pairs.
Resolutions (width$\times$height) are those of the source images, before
model preprocessing.}
\label{tab:supp_sources}
\begin{minipage}[t]{0.488\linewidth}
\centering
\begin{tabularx}{\linewidth}[t]{@{}>{\raggedright\arraybackslash}p{0.27\linewidth}c*{3}{>{\centering\arraybackslash}X}>{\columncolor{msMean}[\tabcolsep][0pt]\centering\arraybackslash}X@{}}
\toprule
\multicolumn{6}{@{}c@{}}{\textbf{RGB--Thermal}} \\
\cmidrule(lr){1-6}
Source & Resolution & Pairs & Train & Test & \textbf{Total} \\
\midrule
M3FD~\cite{M3FD} & 1024$\times$768$^{\ast}$ & 1,034 & 2,279 & 425 & 2,704 \\
MFNet~\cite{MFNET} & 640$\times$480 & 775 & 1,736 & 337 & 2,073 \\
LLVIP~\cite{LLVIP} & 1280$\times$1024 & 750 & 1,584 & 315 & 1,899 \\
FMB~\cite{FMB} & 800$\times$600 & 487 & 986 & 193 & 1,179 \\
HDRT~\cite{HDRT} & 640$\times$480$^{\dagger}$ & 283 & 944 & 160 & 1,104 \\
RoadScene~\cite{RoadScene} & varied & 189 & 365 & 65 & 430 \\
\cdashline{1-6}\noalign{\vskip 0.8pt}
\multicolumn{1}{@{}>{\columncolor{msOurs}[0pt][\tabcolsep]}l}{\textbf{Total}} & \cellcolor{msOurs} & \cellcolor{msOurs}\textbf{3,518} & \cellcolor{msOurs}\textbf{7,894} & \cellcolor{msOurs}\textbf{1,495} & \multicolumn{1}{>{\columncolor{msMeanOurs}[\tabcolsep][0pt]}c@{}}{\textbf{9,389}} \\
\bottomrule
\end{tabularx}
\end{minipage}\hfill
\begin{minipage}[t]{0.488\linewidth}
\centering
\begin{tabularx}{\linewidth}[t]{@{}>{\raggedright\arraybackslash}p{0.27\linewidth}c*{3}{>{\centering\arraybackslash}X}>{\columncolor{msMean}[\tabcolsep][0pt]\centering\arraybackslash}X@{}}
\toprule
\multicolumn{6}{@{}c@{}}{\textbf{RGB--Depth}} \\
\cmidrule(lr){1-6}
Source & Resolution & Pairs & Train & Test & \textbf{Total} \\
\midrule
NYUv2~\cite{NYU_Depth} & 640$\times$480 & 1,320 & 3,696 & 801 & 4,497 \\
2D-3D-S~\cite{2D-3D-S} & 1280$\times$1024 & 1,003 & 2,644 & 585 & 3,229 \\
SUN RGB-D$^{\ddagger}$~\cite{SUN} & 640$\times$480 & 277 & 878 & 163 & 1,041 \\
ARKitScenes~\cite{ARKitScenes} & 1920$\times$1440$^{\S}$ & 236 & 736 & 144 & 880 \\
DIODE~\cite{DIODE} & 1024$\times$768 & 95 & 295 & 54 & 349 \\
 & & & & & \\
\cdashline{1-6}\noalign{\vskip 0.8pt}
\multicolumn{1}{@{}>{\columncolor{msOurs}[0pt][\tabcolsep]}l}{\textbf{Total}} & \cellcolor{msOurs} & \cellcolor{msOurs}\textbf{2,931} & \cellcolor{msOurs}\textbf{8,249} & \cellcolor{msOurs}\textbf{1,747} & \multicolumn{1}{>{\columncolor{msMeanOurs}[\tabcolsep][0pt]}c@{}}{\textbf{9,996}} \\
\bottomrule
\end{tabularx}
\end{minipage}

\smallskip
\begin{minipage}{\linewidth}
\footnotesize\raggedright
$^{\ast}$Some pairs are smaller, \eg, 440$\times$280.\quad
$^{\dagger}$RGB; thermal is 1280$\times$960.\quad
$^{\ddagger}$LSUNTest subset.\quad
$^{\S}$88 pairs are portrait (1440$\times$1920) after rotation.
\end{minipage}
\end{table}

\textbf{RGB--thermal.}
We use the image pairs released by each source and visually check the
pairing, without re-registering the images.
MFNet~\cite{MFNET} stores each pair as one four-channel image, whose
first three channels give the RGB image and whose fourth gives the
thermal image; RoadScene~\cite{RoadScene} provides pairs already cropped
to their registered region.
The scenes are mostly outdoor roads, streets, and surveillance views,
captured by day and at night.
Thermal pixel values are display intensities rather than calibrated
temperatures, so questions about thermal brightness refer to relative
intensity, not to temperature.

\textbf{RGB--depth.}
All depth maps come from depth sensors or 3D scans; none is predicted by
a monocular depth network.
We use the official in-painted depth of NYUv2~\cite{NYU_Depth}, the
camera-space depth of 2D-3D-S~\cite{2D-3D-S}, the decoded sensor depth of
SUN RGB-D~\cite{SUN}, the official high-resolution depth that
ARKitScenes~\cite{ARKitScenes} projects from laser-scan meshes, and the
metric depth of DIODE~\cite{DIODE} with its validity masks.
We store every depth map as a single-channel 16-bit PNG in millimeters;
values of 0 and 65,535 mark invalid pixels and are excluded whenever an
answer is computed from depth (Sec.~\ref{sec:supp_annotation}).
For ARKitScenes, we rotate the RGB and depth images upright with the
provided orientation metadata.
The RGB--depth images are mostly indoor; DIODE adds 51 outdoor pairs.

\subsection{QA Generation, Verification, and Modality Labels}
\label{sec:supp_annotation}

\begin{figure}[!htb]
\centering
\includegraphics[width=\linewidth]{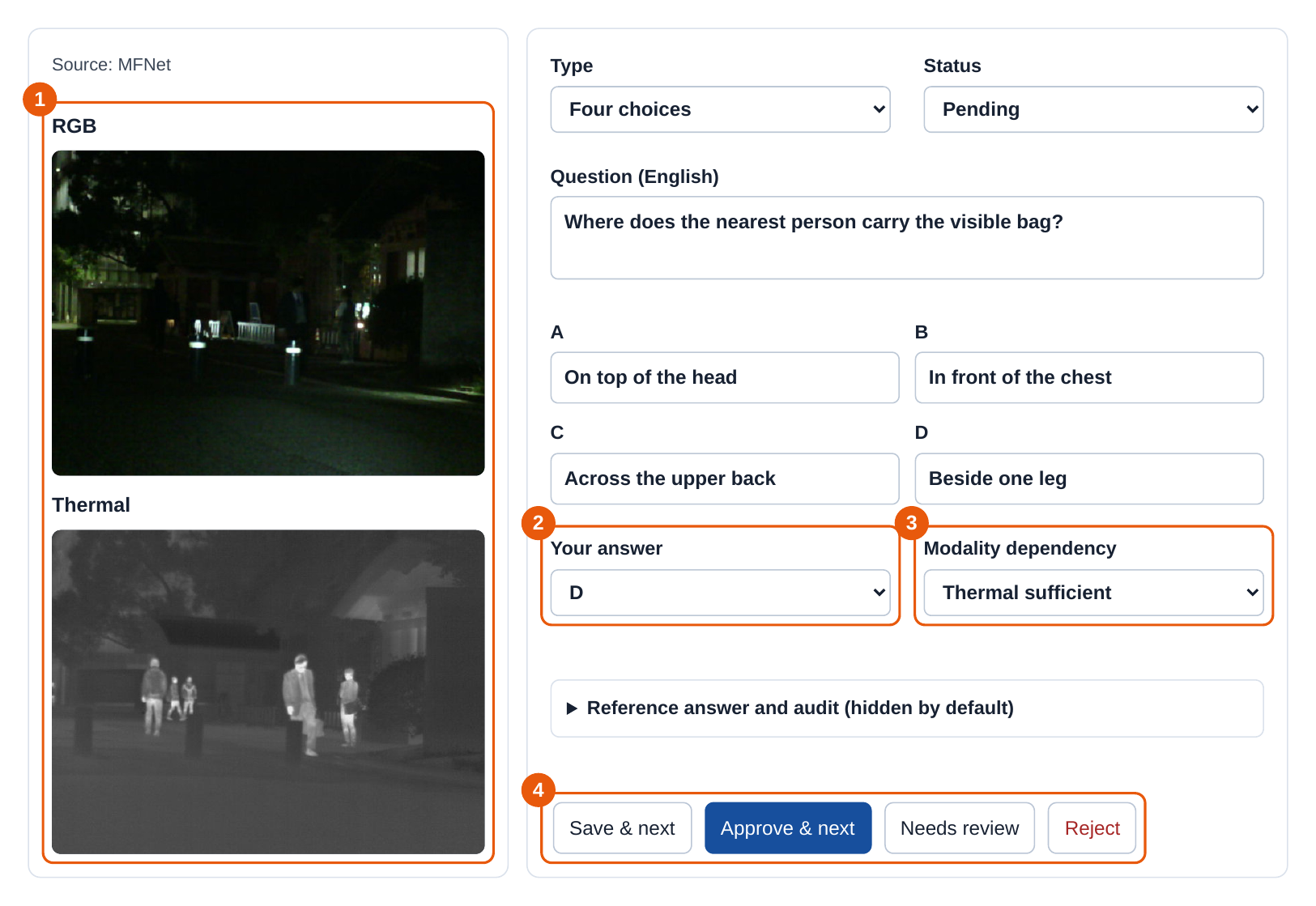}
\caption{\textbf{Review interface for human verification}, shown for an
RGB--thermal pair from MFNet.
The reviewer (1) checks the pairing and the visual evidence in both
images, (2) answers the question independently before opening the hidden
reference answer to check it, (3) labels which sensor holds the decisive
evidence (here thermal, \ie, the Auxiliary label), and (4) approves the QA
pair, flags it for discussion, or rejects it.}
\label{fig:supp_review}
\end{figure}

\textbf{Question generation.}
GPT-6 Astra~\cite{GPT6_Astra} generates candidate QA pairs from each image
pair and our question templates.
RGB--thermal questions cover appearance and color, spatial relations, pose
and action, object and scene categories, and shape and structure, along
with counting, text and symbols, occlusion, and thermal display intensity;
RGB--depth questions cover appearance, object category, spatial layout, and
relative depth.
Tab.~\ref{tab:supp_templates} gives representative templates for each
modality group.
Most RGB--depth questions (59\%) are geometric: they compare the
recorded depth of image regions given in the question, and their answers
are computed from the valid depth values and checked to stay unchanged
under small shifts of the regions.
Every question is four-way multiple choice or yes/no, and the correct
options are balanced (\eg, A/B/C/D = 309/314/302/291 and yes/no =
148/131 on the RGB--thermal test set), so favoring a fixed option brings
no gain.
All questions are reviewed by humans, as described in
Sec.~\ref{sec:sensorvqa} of the main paper.
Each reviewer first answers a question independently and then checks the
answer against the generated reference (Fig.~\ref{fig:supp_review}).

\begin{table}[!t]
\centering
\footnotesize
\setlength{\tabcolsep}{3pt}
\renewcommand{\arraystretch}{1.12}
\setlength{\dashlinedash}{1.5pt}
\setlength{\dashlinegap}{1.5pt}
\caption{\textbf{Representative question templates.}
Templates are abridged from test questions; $\langle\cdot\rangle$ marks a
slot filled for each image pair.
Questions are four-way multiple choice unless marked (Y/N).}
\label{tab:supp_templates}
\begin{minipage}[t]{0.488\linewidth}
\centering
\begin{tabularx}{\linewidth}[t]{@{}>{\centering\arraybackslash}p{0.045\linewidth}l>{\raggedright\arraybackslash}X@{}}
\toprule
\multicolumn{3}{@{}c@{}}{\textbf{RGB--Thermal}} \\
\cmidrule(lr){1-3}
& Type & Template \\
\midrule
\multirow{4}{*}{\rotatebox{90}{\textbf{RGB}}} & Color & What is the main color of $\langle$object$\rangle$ in RGB? \\
 & Text, symbols & What writing appears on $\langle$object$\rangle$? \\
 & Road marking & What road marking is beneath $\langle$object$\rangle$? \\
 & Material & What covers most of $\langle$surface$\rangle$? \\
\cdashline{1-3}\noalign{\vskip 0.8pt}
\multirow{4}{*}{\rotatebox{90}{\textbf{Thermal}}} & Counting & How many $\langle$people$\rangle$ in the image are visible? \\
 & Intensity & Whose $\langle$body part$\rangle$ is brighter in thermal? \\
 & Activity & What is the closest person doing? \\
 & Occlusion & What hides part of $\langle$object$\rangle$? \\
\cdashline{1-3}\noalign{\vskip 0.8pt}
\multirow{4}{*}{\rotatebox{90}{\textbf{Either}}} & Presence & Is $\langle$object$\rangle$ visible $\langle$location$\rangle$? (Y/N) \\
 & Object state & Is $\langle$part$\rangle$ of $\langle$object$\rangle$ open? (Y/N) \\
 & Structure & What structural shape spans $\langle$region$\rangle$? \\
 & Viewpoint & From which viewpoint is $\langle$object$\rangle$ seen? \\
\bottomrule
\end{tabularx}
\end{minipage}\hfill
\begin{minipage}[t]{0.488\linewidth}
\centering
\begin{tabularx}{\linewidth}[t]{@{}>{\centering\arraybackslash}p{0.045\linewidth}l>{\raggedright\arraybackslash}X@{}}
\toprule
\multicolumn{3}{@{}c@{}}{\textbf{RGB--Depth}} \\
\cmidrule(lr){1-3}
& Type & Template \\
\midrule
\multirow{4}{*}{\rotatebox{90}{\textbf{RGB}}} & Color & What color does $\langle$object$\rangle$ have? \\
 & Pattern & Which pattern is visible on $\langle$object$\rangle$? \\
 & Text & Which words are written on $\langle$object$\rangle$? \\
 & Category & What decorates $\langle$location$\rangle$? \\
\cdashline{1-3}\noalign{\vskip 0.8pt}
\multirow{4}{*}{\rotatebox{90}{\textbf{Depth}}} & Nearer of two & Is region P nearer than region Q? (Y/N) \\
 & Nearest / farthest & Which of P--S is nearest (farthest)? \\
 & Closest to reference & Which of P--S is closest in depth to T? \\
 & Same depth layer & Which of P--S shares the depth layer of T? \\
\cdashline{1-3}\noalign{\vskip 0.8pt}
\multirow{4}{*}{\rotatebox{90}{\textbf{Either}}} & Near--far & Is $\langle$A$\rangle$ closer to the camera than $\langle$B$\rangle$? (Y/N) \\
 & Free space & Is there a clear path from $\langle$A$\rangle$ to $\langle$B$\rangle$? (Y/N) \\
 & Layout & What shape does the $\langle$furniture$\rangle$ layout form? \\
 & Counting & How many $\langle$objects$\rangle$ are $\langle$arranged$\rangle$? \\
\bottomrule
\end{tabularx}
\end{minipage}
\end{table}

\textbf{Modality labels.}
Each question is labeled RGB, Auxiliary, or Either by the sensor that
holds its decisive evidence (Sec.~\ref{sec:sensorvqa} of the main paper).
As noted there, the other sensor may still give partial cues; for example,
the color of a familiar object can sometimes be guessed from its shape in
the thermal image.
Questions that combine cues from both sensors, such as an object's RGB
color together with its thermal intensity, are assigned to the group of
the attribute they mainly test.

Tab.~\ref{tab:supp_label_check} checks the labels with the single-sensor
models of the main paper
(Tabs.~\ref{tab:main_results} and~\ref{tab:qwen3_thermal}).
On every backbone and sensor pair, the RGB-only model is more accurate on
RGB questions, and the auxiliary-only model on auxiliary questions, so
the labels separate questions by the sensor that holds the decisive
evidence.
Both models also stay above chance (about 30\%) on questions labeled for
the other sensor, consistent with the partial cues noted above.

\begin{table}[!htb]
\centering
\small
\setlength{\tabcolsep}{4pt}
\renewcommand{\arraystretch}{1.08}
\caption{\textbf{Accuracy (\%) of single-sensor models on each modality
group.}
Results are from Tabs.~\ref{tab:main_results} and~\ref{tab:qwen3_thermal}
of the main paper.
Shaded columns are the model matching the label of the group; bold marks
the better model on RGB and auxiliary questions.}
\label{tab:supp_label_check}
\begin{tabularx}{\linewidth}{
    >{\raggedright\arraybackslash}p{0.075\linewidth}
    >{\raggedright\arraybackslash}p{0.19\linewidth}
    >{\columncolor{msMean}\centering\arraybackslash}X
    >{\centering\arraybackslash}X
    >{\centering\arraybackslash}X
    >{\columncolor{msMean}\centering\arraybackslash}X
    *{2}{>{\centering\arraybackslash}X}
}
\toprule
\multirow{2}{*}{Sensors} & \multirow{2}{*}{Backbone}
& \multicolumn{2}{c}{\textbf{RGB questions}}
& \multicolumn{2}{c}{\textbf{Auxiliary questions}}
& \multicolumn{2}{c}{\textbf{Either questions}} \\
\cmidrule(lr){3-4}\cmidrule(lr){5-6}\cmidrule(lr){7-8}
& & RGB-only & Aux-only & RGB-only & Aux-only & RGB-only & Aux-only \\
\midrule
\multirow{3}{*}{\textbf{RGB--T}}
 & Qwen2.5-VL-3B      & \textbf{79.84} & 63.61 & 57.14 & \textbf{66.92} & 80.87 & 77.45 \\
 & LLaVA-OneVision-7B & \textbf{84.03} & 71.20 & 68.05 & \textbf{78.57} & 85.60 & 84.42 \\
 & Qwen3-VL-8B        & \textbf{86.39} & 73.56 & 77.07 & \textbf{83.08} & 90.55 & 88.08 \\
\midrule
\multirow{2}{*}{\textbf{RGB--D}}
 & Qwen2.5-VL-3B      & \textbf{92.24} & 73.17 & 66.35 & \textbf{72.10} & 84.98 & 68.38 \\
 & LLaVA-OneVision-7B & \textbf{96.45} & 75.39 & 69.99 & \textbf{83.03} & 85.77 & 76.28 \\
\bottomrule
\end{tabularx}
\end{table}

\subsection{Statistics and QA Examples}
\label{sec:supp_examples}

\begin{figure}[!htb]
\centering
\includegraphics[width=\linewidth]{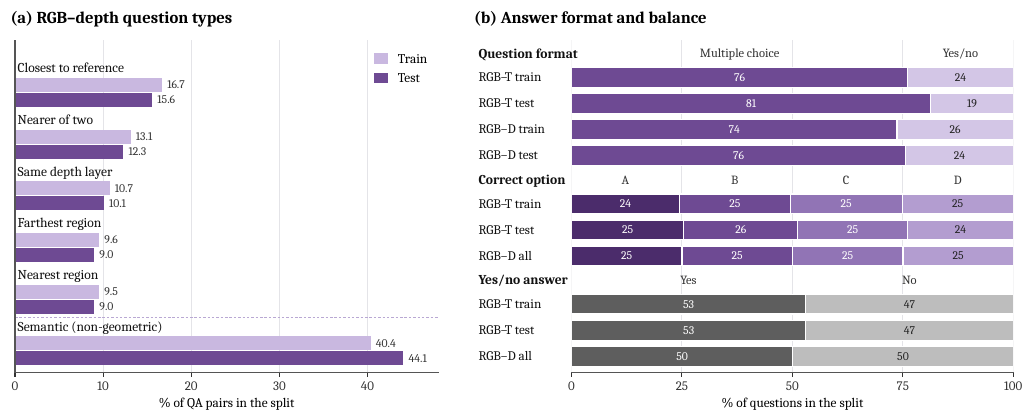}
\caption{\textbf{Question statistics of SensorVQA.}
(a) The five geometric question types of RGB--depth, separated by the dashed
line from the remaining semantic questions.
(b) Share of multiple-choice and yes/no questions, and distribution of the
correct options.}
\label{fig:supp_stats}
\end{figure}

Fig.~\ref{fig:supp_stats} complements Fig.~\ref{fig:dataset}(b) of the
main paper with the statistics of each split.
RGB--depth questions consist of the five geometric types and of semantic
questions about appearance, object category, and spatial layout
(Fig.~\ref{fig:supp_stats}(a)).
The training and test splits have broadly similar distributions.
Three quarters of the questions are multiple choice and one quarter are
yes/no, and the correct options are close to uniform: each of A--D accounts
for 24--26\% of the multiple-choice answers, and yes for 50--53\% of the
yes/no answers (Fig.~\ref{fig:supp_stats}(b)).

\begin{figure}[p]
\centering
\includegraphics[width=\linewidth]{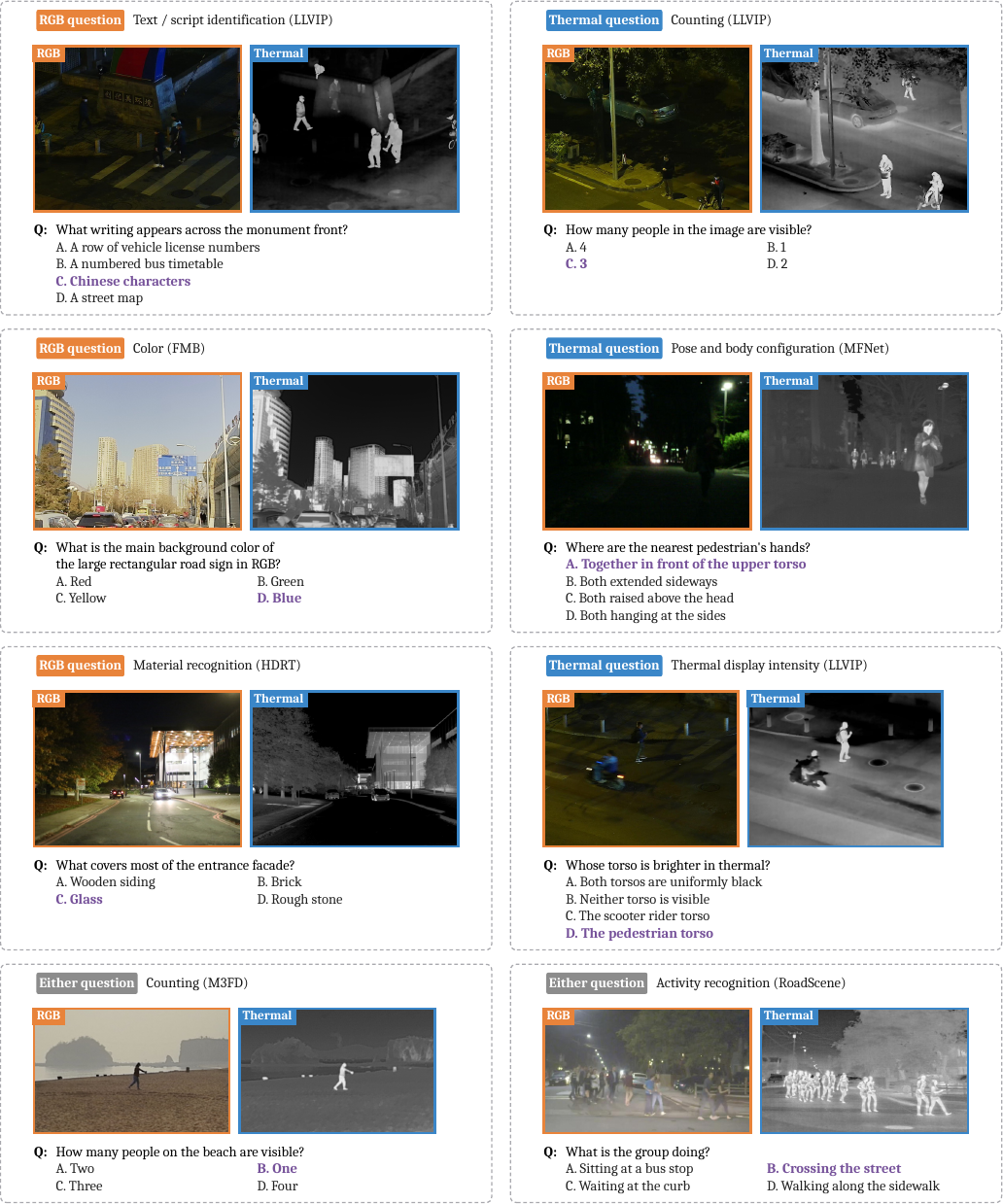}
\caption{\textbf{RGB--thermal test examples.}
Rows 1--3 show RGB questions (left) and thermal questions (right); row 4
shows Either questions.
The colored tag gives the modality group, followed by the question type
and source.
Thermal images show the stored display intensity in grayscale.
The correct answer is in bold purple.}
\label{fig:supp_ex_t}
\end{figure}

\begin{figure}[p]
\centering
\includegraphics[width=\linewidth]{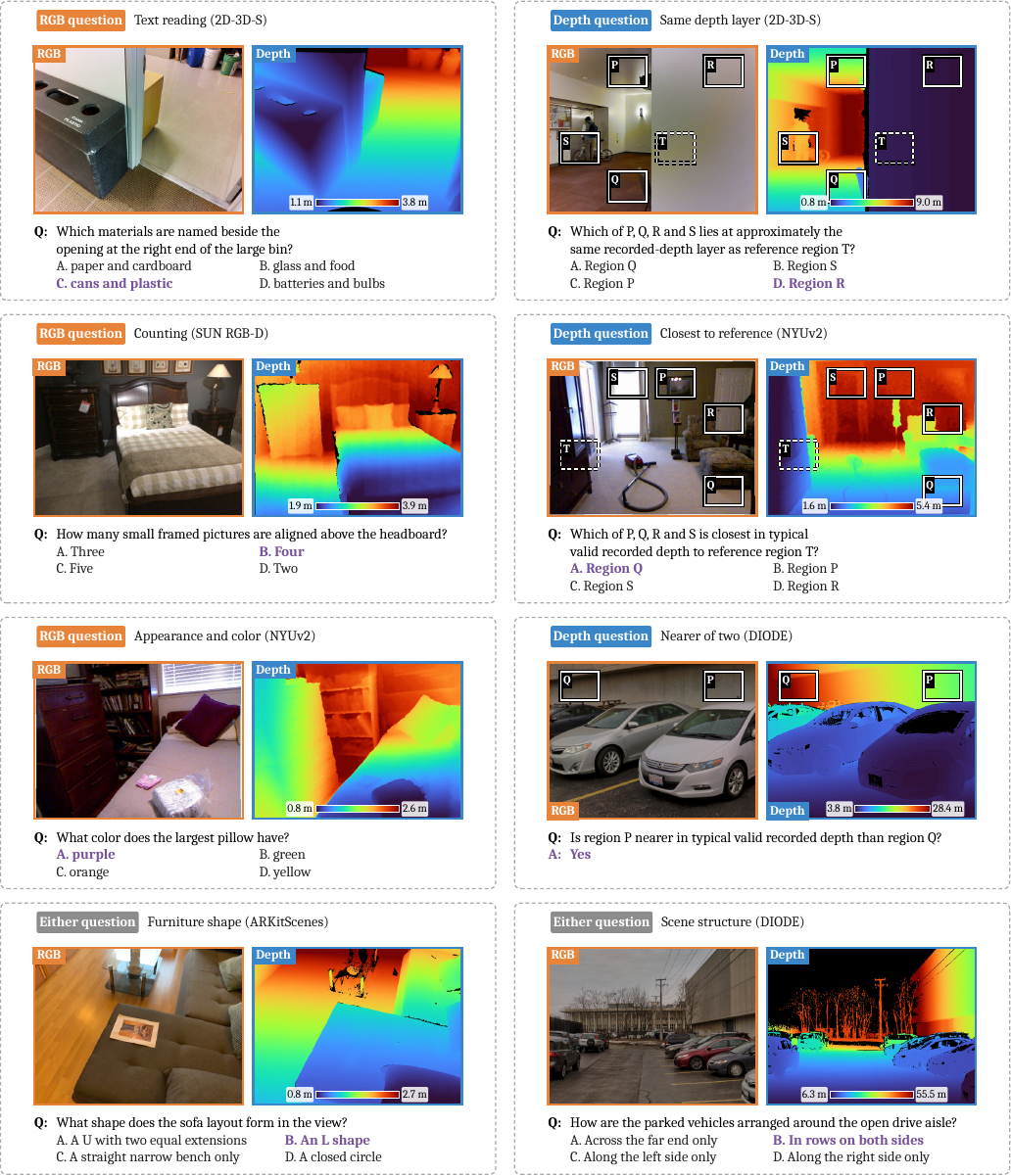}
\caption{\textbf{RGB--depth test examples.}
Rows 1--3 show RGB questions (left) and depth questions (right); row 4
shows Either questions.
Depth is color-coded per image from near (blue) to far (red), with the
range in meters below each map.
Boxes mark the regions named in the question, and the dashed box T is the
reference region.
Other displays follow Fig.~\ref{fig:supp_ex_t}.}
\label{fig:supp_ex_d}
\end{figure}

Figs.~\ref{fig:supp_ex_t} and~\ref{fig:supp_ex_d} show 16 test
questions, eight for each sensor pair, drawn from all 11 sources and all
three modality groups.
RGB questions ask about cues that RGB shows more clearly, such as writing
on a monument, the color of a road sign, or the color of a pillow.
Auxiliary questions ask about cues that the other sensor shows more
clearly, such as people at night or the relative depth of the regions
named in the question.
Either questions, such as how many people stand on a beach or what shape
a sofa layout forms, can be answered from both images.

\section{Implementation Details}
\label{sec:supp_impl}

\subsection{Training P2F and Its Scoring Heads}
\label{sec:supp_impl_p2f}

\textbf{Two training stages.}
Stage~1 fine-tunes the model with cross-modal interaction on all $2N_i$
tokens for five epochs, without pruning.
Stage~2 adds the visual quality and text relevance heads, enables pruning, and
trains one model for each budget $K$ for another five epochs, each initialized
from the stage-1 checkpoint.
The trainable modules are those of Sec.~\ref{sec:setup}; in stage~2, the
first four decoder layers, which compute the attention prior, keep their
stage-1 weights.
The two heads learn from different signals: the quality head only from
synthetic degradations, and the relevance head only from the answer loss.

\begin{figure}[t]
\centering
\includegraphics[width=\linewidth]{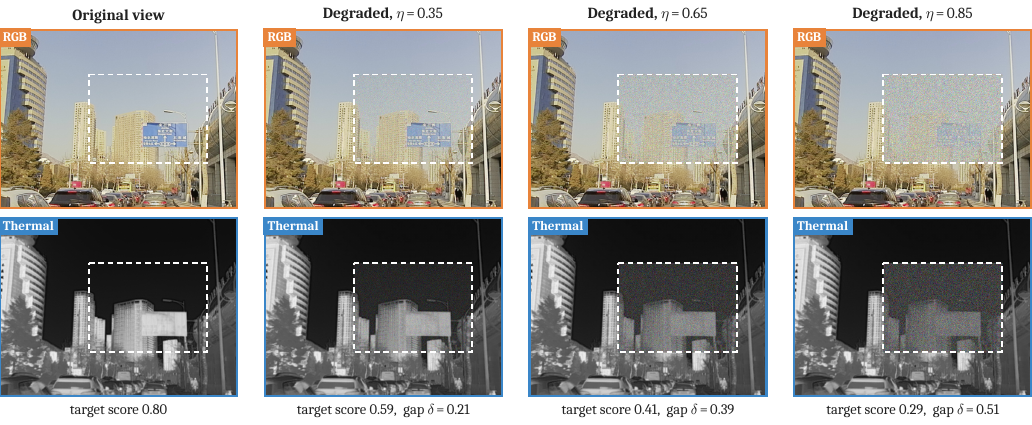}
\caption{\textbf{Degraded views for training the visual quality head.}
Within the dashed rectangle, contrast is reduced and noise is added following
Eq.~\eqref{eq:supp_degrade}.
Below each view are the target score of a token inside the rectangle and the
target gap $\delta$ to the original view.}
\label{fig:supp_degrade}
\end{figure}

\textbf{Training the visual quality head.}
The head scores each projected token before the language model, with a
stop-gradient on its input, and sees neither the question nor the sensor.
Its output layer is zero-initialized, so every token starts at $q_j=0.5$.
To create a degraded view, we take a rectangle covering about half the height
and width of the valid token grid at a random location, and replace each
normalized input value $x$ in it by
\begin{equation}
  \tilde{x}=\mu+(1-0.85\eta)(x-\mu)+0.35\,\eta\,\epsilon,
  \qquad \epsilon\sim\mathcal{N}(0,1),
  \label{eq:supp_degrade}
\end{equation}
where $\mu$ is the per-channel mean of the region and the severity
$\eta\in\{0.35,0.65,0.85\}$ sets both the contrast reduction and the noise
level (Fig.~\ref{fig:supp_degrade}).
Both views are encoded without gradients, and the loss uses only the tokens
inside the rectangle.
For such a token with original score $q_j$ and degraded score $\tilde{q}_j$,
Eq.~\eqref{eq:quality_loss} asks the gap $q_j-\tilde{q}_j$ to match
$\delta_j=0.6\eta$, and a small absolute term,
$0.05\,[(q_j-0.8)^2+(\tilde{q}_j-0.8+0.6\eta)^2]$, fixes the scale of the
scores.
The quality loss is added with weight $\lambda_{\mathrm{aux}}=0.1$ on every
fourth micro-batch, using at most two image pairs.
Since the selection score uses $\log\operatorname{sg}(q_j)$, the answer loss
never reaches this head, so it learns a question-independent notion of
reliability rather than one shaped by the answers.

\textbf{Training the text relevance head.}
The relevance head has no direct label.
Its two residual branches start at zero, so at the beginning of stage~2 the
ranking follows the attention prior $a_j$, which is detached from the
gradient, and the branches learn corrections to it from the answer loss through
the straight-through estimator (Algorithm~\ref{alg:supp_selection}).

\noindent
\begin{minipage}[t]{0.50\linewidth}
\vspace{0pt}
\setlength{\parindent}{1em}
\noindent At greedy step $k$, the forward pass uses the selected token
$\mathbf{o}_{j_k}$ unchanged, while the backward pass gives each unselected
candidate $j$ the gradient
\begin{equation}
  \frac{\partial\mathcal{L}_{\mathrm{QA}}}{\partial z_{kj}}
  =\pi_{kj}\Big(\mathbf{g}_k^{\top}\mathbf{o}_j
  -\textstyle\sum_{u}\pi_{ku}\,\mathbf{g}_k^{\top}\mathbf{o}_u\Big),
  \label{eq:supp_ste_grad}
\end{equation}
where
$\mathbf{g}_k=\partial\mathcal{L}_{\mathrm{QA}}/\partial\mathbf{o}_{j_k}$,
$z_{kj}$ is the bracketed score in Eq.~\eqref{eq:coverage_selection},
$\pi_{kj}$ its softmax over the unselected candidates, and the softmax
temperature is 1.
The term $\mathbf{g}_k^{\top}\mathbf{o}_j$ estimates, to first order, how the
answer loss would change if candidate $j$ filled step $k$, so training raises
the scores of tokens that would lower the loss and lowers the rest.
The gradient reaches $r_j^{g}$ and $r_j^{f}$, while the prior, the quality
score, and the coverage term stay fixed.
Through the sensor embedding $\mathbf{e}_{m(j)}$ and the question features,
the head thus learns which sensor and which locations a question needs.

\textbf{Inference.}
Selection runs once at prefill with $\lambda=0.25$ and $\lambda_c=1.0$;
kept tokens retain their original position indices.
\end{minipage}\hfill
\begin{minipage}[t]{0.465\linewidth}
\vspace{0pt}
\captionsetup{type=algorithm,name=Algorithm}
\caption{\textbf{Coverage-aware selection.} Runs once at prefill and keeps
$K$ of the $2N_i$ candidates.}
\label{alg:supp_selection}
\vspace{0pt}
\rule{\linewidth}{0.6pt}
\footnotesize\linespread{1.07}\selectfont
\begin{algorithmic}[1]
\Require scores $s_j$ and normalized attention $\hat{A}_{\ell j}$ of the
  $2N_i$ candidates, budget $K$, weight $\lambda_c$
\State $\mathcal{S}\gets\varnothing$;\; $c_\ell\gets0$ for all $\ell$
\For{$k=1,\dots,K$}
  \For{$j\notin\mathcal{S}$}
    \State $\Delta_j\gets\frac{1}{L_q}\sum_\ell\max(\hat{A}_{\ell j}-c_\ell,0)$
    \State $z_j\gets s_j+\lambda_c\Delta_j$
  \EndFor
  \State $j_k\gets\arg\max_{j\notin\mathcal{S}} z_j$
    \Comment{ties: $s_j$, $a_j$, index}
  \If{training}
    \State $\pi_j\gets\mathrm{softmax}_{j\notin\mathcal{S}}(z_j/\tau)$
    \State pass $\mathbf{o}_{j_k}+\sum_{j\notin\mathcal{S}}
      (\pi_j-\operatorname{sg}(\pi_j))\operatorname{sg}(\mathbf{o}_j)$
  \EndIf
  \State $\mathcal{S}\gets\mathcal{S}\cup\{j_k\}$;\;
    $c_\ell\gets\max(c_\ell,\hat{A}_{\ell j_k})$ for all $\ell$
\EndFor
\State \Return $\mathcal{S}$ in the original token order
\end{algorithmic}
\vspace{-4pt}
\rule{\linewidth}{0.6pt}

\end{minipage}

\subsection{Baseline Implementations under Matched Budgets}
\label{sec:supp_impl_baselines}

All baselines use the same backbone, input preprocessing, training split,
prompts, and evaluation as P2F.
Every model is trained for the same total of ten epochs with AdamW and a cosine
schedule and selects its checkpoint in the same way.
The full-token, single-sensor, and position-wise fusion models train for ten
epochs in a single stage, while the FT variants of the token compression
methods follow the two stages of P2F: five epochs with all $2N_i$ tokens and
five epochs with compression enabled, with one model per budget.
Tab.~\ref{tab:supp_baselines} lists the visual tokens of each method.
Budgets count the valid visual tokens that the language model keeps, so padding
is excluded for every method.
Position-wise fusion methods merge spatially corresponding tokens of the two
streams into $N_i$ tokens before the language model.
FastV and SparseVLM select $K$ tokens from both sensors jointly, without
per-sensor quotas, whereas VisionZip selects within each image and keeps $K/2$
tokens from each sensor.
Without fine-tuning, they are applied at inference to the ten-epoch full-token
model trained with all $2N_i$ tokens; the FT variants are trained with
compression enabled as described above.
Like P2F, FastV and SparseVLM prune inside the language model, so their first
layers also process all $2N_i$ candidates, whereas VisionZip selects before it.

\begin{table}[t]
\centering
\footnotesize
\setlength{\tabcolsep}{3pt}
\setlength{\dashlinedash}{1.5pt}
\setlength{\dashlinegap}{1.5pt}
\begin{minipage}[t]{0.485\linewidth}
\vspace{0pt}
\renewcommand{\arraystretch}{1.60}
\caption{\textbf{Visual tokens of each method.} In: tokens entering the
LLM; Kept: tokens after reduction. Padding is not counted.}
\label{tab:supp_baselines}
\begin{tabularx}{\linewidth}{>{\raggedright\arraybackslash}p{0.29\linewidth}
  >{\raggedright\arraybackslash}X ccc}
\toprule
Method & Token reduction & In & Kept & Trained \\
\midrule
Concatenation & none & $2N_i$ & $2N_i$ & \checkmark \\
Gemini~\cite{Geminifusion} & none & $2N_i$ & $2N_i$ & \checkmark \\
\cdashline{1-5}\noalign{\vskip 1.5pt}
RGB-only & auxiliary image dropped & $N_i$ & $N_i$ & \checkmark \\
Auxiliary-only & RGB image dropped & $N_i$ & $N_i$ & \checkmark \\
\cdashline{1-5}\noalign{\vskip 1.5pt}
GeminiFusion~\cite{Geminifusion} & \multirow{4}{*}{merged by position} & $N_i$ & $N_i$ & \checkmark \\
DualVision~\cite{DualVision} & & $N_i$ & $N_i$ & \checkmark \\
TokenFusion~\cite{TokenFusion} & & $N_i$ & $N_i$ & \checkmark \\
C2Former~\cite{C2Former} & & $N_i$ & $N_i$ & \checkmark \\
\cdashline{1-5}\noalign{\vskip 1.5pt}
VisionZip~\cite{VisionZip} & before the LLM & $K$ & $K$ & $\times$\,/\,FT \\
FastV~\cite{FastV} & inside the LLM & $2N_i$ & $K$ & $\times$\,/\,FT \\
SparseVLM~\cite{SparseVLM} & inside the LLM & $2N_i$ & $K$ & $\times$\,/\,FT \\
\cdashline{1-5}\noalign{\vskip 1.5pt}
\rowcolor{msOurs}
\textbf{P2F (Ours)} & after layer 4 & $2N_i$ & $K$ & \checkmark \\
\bottomrule
\end{tabularx}
\end{minipage}\hfill
\begin{minipage}[t]{0.485\linewidth}
\vspace{0pt}
\renewcommand{\arraystretch}{1.08}
\caption{\textbf{Terms of the text relevance score} (Mean, \%).
Rows 2--4 each remove one term of $r_j$; the last row uses visual quality
alone.}
\label{tab:supp_relevance}
\begin{tabularx}{\linewidth}{*{3}{>{\centering\arraybackslash}p{0.11\linewidth}}
  *{2}{>{\centering\arraybackslash}X}}
\toprule
\multicolumn{3}{c}{\textbf{Relevance terms}}
& \multicolumn{2}{c}{\textbf{Retained tokens}} \\
\cmidrule(lr){1-3}\cmidrule(lr){4-5}
$\log a_j$ & $r_j^{g}$ & $r_j^{f}$ & $N_i$ & 48 \\
\midrule
\rowcolor{msOurs}
$\checkmark$ & $\checkmark$ & $\checkmark$ & \textbf{79.22} & \textbf{77.32} \\
$\times$ & $\checkmark$ & $\checkmark$ & 77.80 & 75.92 \\
$\checkmark$ & $\times$ & $\checkmark$ & 78.54 & 76.21 \\
$\checkmark$ & $\checkmark$ & $\times$ & 78.42 & 76.06 \\
$\times$ & $\times$ & $\times$ & 78.52 & 72.90 \\
\bottomrule
\end{tabularx}

\vspace{8pt}
\caption{\textbf{Weight $\lambda$ of visual quality} (Mean, \%).
Shading marks the default $\lambda$; bold marks the best result.}
\label{tab:supp_lambda}
\begin{tabularx}{\linewidth}{>{\centering\arraybackslash}p{\dimexpr0.33\linewidth+4\tabcolsep\relax}
  *{2}{>{\centering\arraybackslash}X}}
\toprule
& \multicolumn{2}{c}{\textbf{Retained tokens}} \\
\cmidrule(lr){2-3}
$\lambda\vphantom{r_j^{f}}$ & $N_i$ & 48 \\
\midrule
0 & 78.46 & 75.97 \\
0.125 & 78.94 & 76.38 \\
\rowcolor{msOurs}
0.25 & 79.22 & \textbf{77.32} \\
0.5 & \textbf{79.26} & 76.42 \\
1.0 & 79.08 & 77.28 \\
\bottomrule
\end{tabularx}
\end{minipage}
\end{table}

\section{Additional Ablations of P2F Components}
\label{sec:supp_ablation}

Tab.~\ref{tab:component_ablation} of the main paper removes each component
of P2F as a whole.
This section looks inside the selection score
$s_j=r_j+\lambda\log q_j$ of Eq.~\eqref{eq:question_relevance}: we ablate
the three terms of the text relevance score $r_j$
(Sec.~\ref{sec:supp_abl_relevance}) and vary the weight $\lambda$ that
balances it against visual quality (Sec.~\ref{sec:supp_abl_lambda}).
As in the main paper, all variants use Qwen2.5-VL-3B on RGB--thermal, and
each changes only the stated part of the score.
We report Mean at two budgets: $N_i$, where P2F keeps half of the $2N_i$
candidates, and 48 tokens, a quarter of $N_{\mathrm{ref}}$, where selection
errors are costly.

\subsection{Terms of the Text Relevance Score}
\label{sec:supp_abl_relevance}

\textbf{Setup.}
The relevance score $r_j=\log a_j+r_j^{g}+r_j^{f}$ combines three terms
(Sec.~\ref{sec:relevance}).
The attention prior $\log a_j$ is read from the question-to-visual attention
of the fourth decoder layer and needs no extra parameters.
The global residual $r_j^{g}$ compares each token with the mean question
representation and, through the sensor embedding, learns which sensor a
question favors.
The fine residual $r_j^{f}$ matches each token with individual question
words, such as a color or a body part.
Both residuals are zero-initialized and are trained to correct the prior
(Sec.~\ref{sec:supp_impl_p2f}).
We remove one term at a time (Tab.~\ref{tab:supp_relevance}, rows 2--4);
without $\log a_j$, the residuals must rank the tokens on their own.

\textbf{Results.}
Removing any term lowers Mean at both budgets, so the three terms are
complementary.
The attention prior matters most: without it, Mean drops by 1.42 points at
$N_i$ and 1.40 points at 48 tokens.
The residuals then have to learn the whole ranking from the answer loss, and
errors in this ranking can discard tokens that a question needs.
At $N_i$, Mean even falls below ranking by visual quality alone (last row),
which ignores the question and cannot be misled in this way.
At 48 tokens, the order reverses (75.92 vs.\ 72.90), since ignoring the
question costs more when few tokens are kept.
The global and fine residuals add 0.68--1.26 points each, more at 48 tokens
than at $N_i$, since a tighter budget leaves less room for ranking errors.

\subsection{Weight of Visual Quality}
\label{sec:supp_abl_lambda}

\textbf{Setup.}
$\lambda$ balances question relevance against visual quality in
$s_j=r_j+\lambda\log q_j$.
Since $q_j\in(0,1)$, $\lambda\log q_j$ is a penalty that grows as a
token's quality drops: a larger $\lambda$ discards degraded tokens more
readily, even if they match the question, whereas $\lambda=0$ ranks tokens
by question relevance alone.
We vary $\lambda$ from 0 to 1.0 around the default 0.25
(Tab.~\ref{tab:supp_lambda}).

\textbf{Results.} $\lambda=0$ gives the same Mean as the variant without visual
quality in Tab.~\ref{tab:component_ablation} of the main paper. Every
$\lambda>0$ improves on it at both budgets, by
0.48--0.80 points at $N_i$ and 0.41--1.35 points at 48 tokens. At $N_i$, the
result is stable for $\lambda\ge 0.25$ (within 0.18 points). At 48 tokens it is
more sensitive to $\lambda$, ranging from 76.42 to 77.32 for $\lambda\ge 0.25$.
We use $\lambda=0.25$ in all other experiments.

\section{Qualitative Results of Token Selection}
\label{sec:supp_vis}

This section shows how the two scores of P2F respond to the input and to the
question, using Qwen2.5-VL-3B models trained as in
Sec.~\ref{sec:supp_impl_p2f}.
We probe each score with a controlled change while keeping the other factor
fixed.
Visual quality is probed by corrupting a local region of one input while the
question stays the same, which applies in the same way to both sensor pairs
(Sec.~\ref{sec:supp_vis_quality}).
Text relevance is probed by changing the question while the input stays the
same (Sec.~\ref{sec:supp_vis_relevance}).
A single scene shows this response clearly only when two questions about it
rely on different sensors at different locations, such as a color in the RGB
image and people in the thermal image.
We therefore show per-scene examples for RGB--thermal, and measure the
response over the whole test split for RGB--depth, as Fig.~\ref{fig:share} of
the main paper does for RGB--thermal.
In all panels, kept tokens are those that P2F passes on after layer 4.
The questions in the examples are simple probes written for these figures, and
the scenes were selected for clarity, so the examples illustrate how selection
behaves rather than measure accuracy.
Since the interaction exchanges cues between paired tokens, a kept token can
also carry information from the other sensor.

\subsection{Visual Quality under Input Corruption}
\label{sec:supp_vis_quality}

\begin{figure}[t]
\centering
\includegraphics[width=\linewidth]{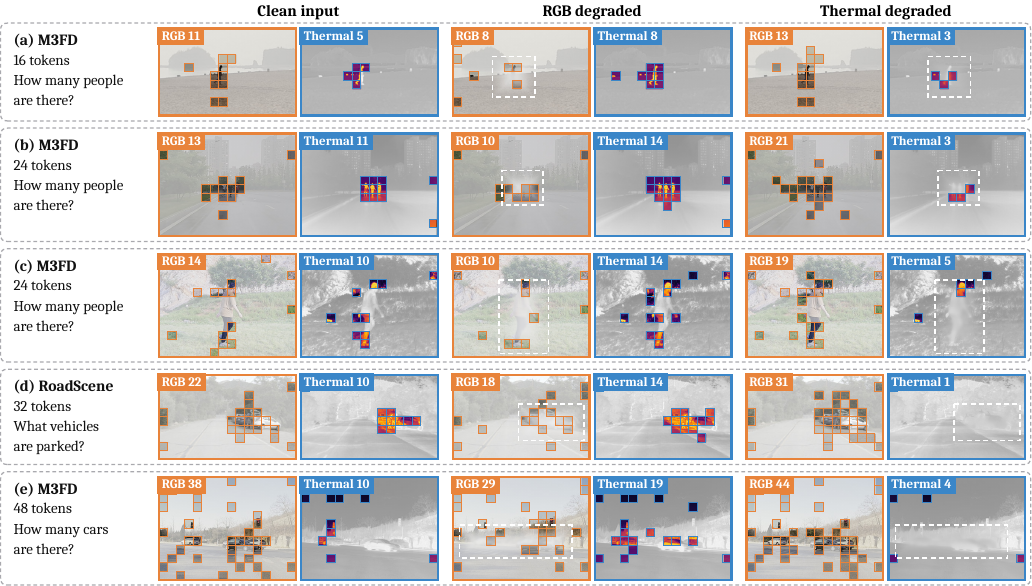}
\caption{\textbf{Same question, different input quality.}
Columns show the clean input and inputs with synthetic haze in the dashed box.
Kept RGB tokens keep their colors (orange outlines), kept thermal tokens use
an inferno map (blue outlines), pruned regions are faded, and tags count the
kept tokens from each sensor.}
\label{fig:supp_vis_quality}
\end{figure}

\textbf{RGB--thermal.}
Fig.~\ref{fig:supp_vis_quality} keeps the question fixed and adds synthetic
haze to a local region of one image (dashed boxes).
When the RGB region is degraded, P2F keeps fewer RGB tokens and more thermal
tokens in every scene, \eg, 19 instead of 10 thermal tokens in (e).
When the thermal region is degraded, the allocation reverses: only 1 to 5
thermal tokens remain, and more RGB tokens cover the queried objects.
Since the question is the same in all three columns, the shift comes from the
quality of the input, not from the question.

\begin{figure}[t]
\centering
\includegraphics[width=\linewidth]{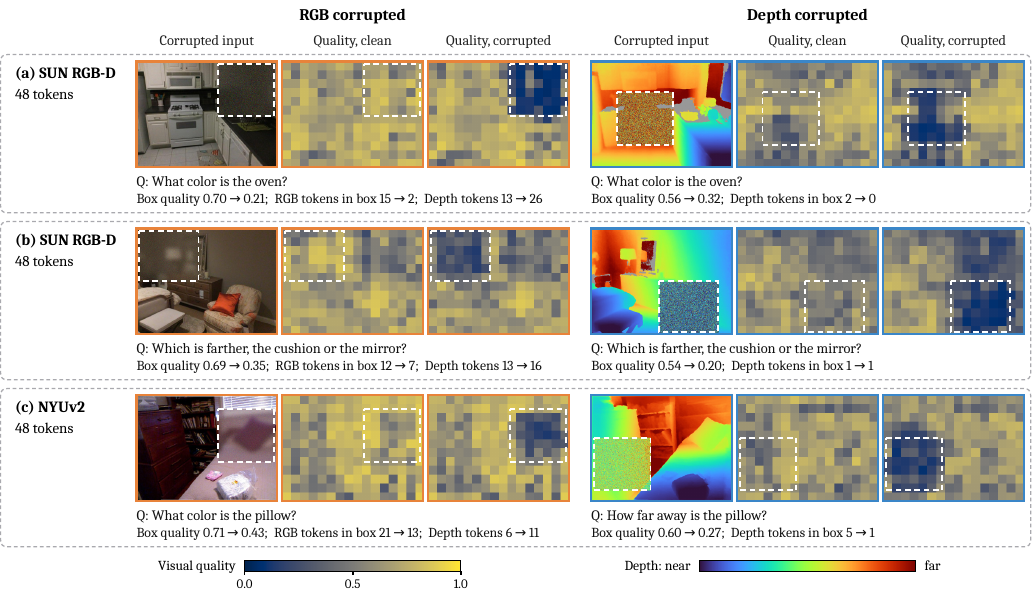}
\caption{\textbf{Visual quality on RGB--depth} (48 tokens).
For each scene, the RGB image (left) or the depth map (right) is corrupted
inside the dashed box; the quality maps show the scores of the corrupted
sensor before and after the corruption.
Below each example are the mean quality score of the tokens in the box and
the number of kept tokens before and after the corruption.}
\label{fig:supp_vis_depth}
\end{figure}

\textbf{RGB--depth.}
Fig.~\ref{fig:supp_vis_depth} repeats the test with the RGB--depth model at 48
tokens.
A local region of the RGB image is blurred, reduced in contrast, and given
noise, or a local region of the depth map is flattened and given noise; pixels
outside the box are unchanged.
In both sensors, the quality scores drop inside the box, by 0.24 to 0.49, and
change by at most 0.07 outside it.
When RGB is corrupted, P2F removes many of the RGB tokens in the box, \eg,
15 of them become 2 in (a), and keeps more depth tokens in every scene.
When depth is corrupted, the depth tokens in the box drop from 2 to 0 and from
5 to 1 in (a) and (c), but the total number of depth tokens does not
consistently fall, since at this budget most kept tokens come from RGB and few
depth tokens lie inside the box to begin with.
All corruptions are synthetic and only probe the quality head; they do not
show how P2F handles real sensor failures.

\subsection{Text Relevance across Questions}
\label{sec:supp_vis_relevance}

\begin{figure}[t]
\centering
\includegraphics[width=\linewidth]{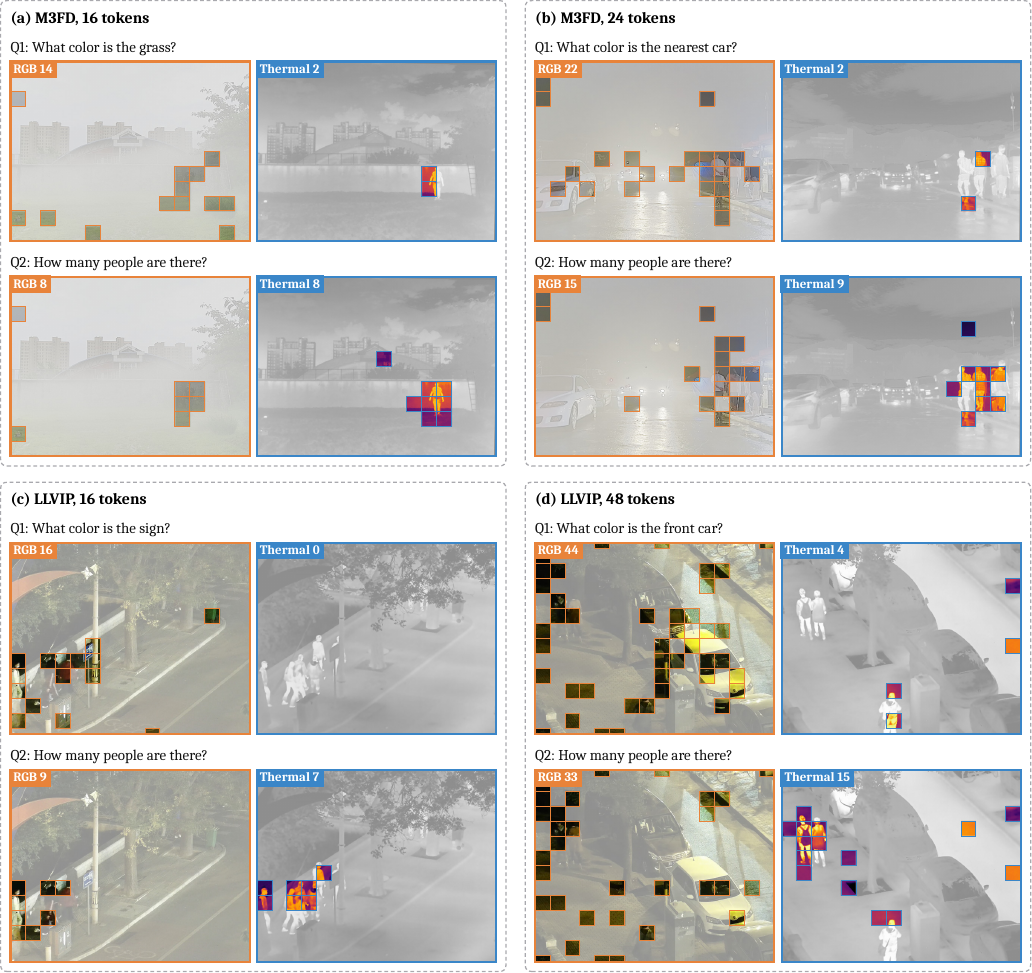}
\caption{\textbf{Same scene, different questions} at budgets from 16 to 48
tokens.
Displays follow Fig.~\ref{fig:supp_vis_quality}.}
\label{fig:supp_vis_question}
\end{figure}

\textbf{Per-scene examples.}
Fig.~\ref{fig:supp_vis_question} asks two questions about each RGB--thermal
scene at budgets from 16 to 48 tokens.
For a color question, P2F spends most of the budget on RGB tokens of the
queried object, such as the grass, the car, or the sign, and keeps at most
four thermal tokens.
For a counting question about the same scene, it moves part of the budget to
thermal tokens on the people, which rise from 0--4 to 7--15, \eg, from 4 to
15 at 48 tokens in (d).
In (a), the thermal tokens cover the whole silhouette of a person who is
barely visible in the hazy RGB image.
The input images are identical in both rows, so the change comes from the
question alone.

\noindent
\begin{minipage}[t]{0.49\linewidth}
\vspace{0pt}
\textbf{Over the test split.}
Fig.~\ref{fig:supp_share} reports the share of kept depth tokens for the
RGB and depth questions of the RGB--depth test split.
Depth questions keep a larger share of depth tokens than RGB questions at
every budget, and the gap widens as the budget shrinks, from $1.52\times$ at
128 tokens to $3.61\times$ at 16 tokens, where depth questions keep 40\%
depth tokens and RGB questions 11\%.
With $K=N_i$ (Dyn.), the ratio is $1.58\times$.
For RGB questions, the depth share stays between 11\% and 17\% at every
budget.
This mirrors RGB--thermal, where the gap grows from $1.1\times$ to $2.8\times$
(Fig.~\ref{fig:share}), so text relevance follows the question on both sensor
pairs.
\end{minipage}\hfill
\begin{minipage}[t]{0.465\linewidth}
\vspace{0pt}
\centering
\includegraphics[width=\linewidth]{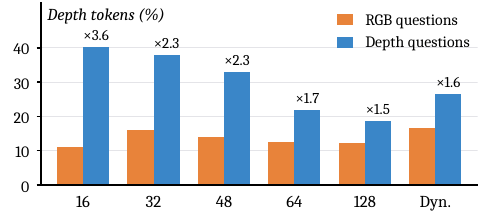}
\captionsetup{skip=3pt}
\captionof{figure}{\textbf{Depth-token share on RGB--depth.} Ratios compare
depth questions with RGB questions.}
\label{fig:supp_share}
\end{minipage}

\medskip
\noindent
\begin{minipage}[t]{0.555\linewidth}
\vspace{0pt}
\textbf{Removing the kept auxiliary tokens.}
To test whether the few auxiliary tokens kept by P2F matter, we remove all
kept thermal or depth tokens from the 48-token models at inference and keep
exactly the same RGB tokens, without reselecting or rescoring them
(Tab.~\ref{tab:supp_removal}).
Accuracy falls by 14.66 points on thermal questions and by 17.93 points on
depth questions, while RGB questions change by at most 0.66 points and
Either questions by at most 3.07.
These few tokens thus carry evidence that the kept RGB tokens do not
provide, and removing them mainly hurts the questions whose decisive
evidence lies in the auxiliary sensor.
\end{minipage}\hfill
\begin{minipage}[t]{0.415\linewidth}
\vspace{0pt}
\centering
\footnotesize
\setlength{\tabcolsep}{3pt}
\renewcommand{\arraystretch}{1.0}
\setlength{\dashlinedash}{1.5pt}
\setlength{\dashlinegap}{1.5pt}
\captionof{table}{\textbf{Removing the kept auxiliary tokens}
(48 tokens, accuracy in \%).
w/o aux.\ removes the kept thermal or depth tokens and leaves the kept
RGB tokens unchanged.}
\label{tab:supp_removal}
\begin{tabularx}{\linewidth}{@{}>{\raggedright\arraybackslash}p{0.17\linewidth}
  >{\raggedright\arraybackslash}X ccc@{}}
\toprule
Sensors & Questions & P2F & w/o aux. & \textbf{$\Delta$} \\
\midrule
\multirow{3}{*}{\textbf{RGB--T}} & RGB & 79.84 & 79.32 & $-$0.52 \\
 & Thermal & 68.42 & 53.76 & \textbf{$-$14.66} \\
 & Either & 83.71 & 80.64 & $-$3.07 \\
\cdashline{1-5}\noalign{\vskip 1.2pt}
\multirow{3}{*}{\textbf{RGB--D}} & RGB & 88.03 & 88.69 & $+$0.66 \\
 & Depth & 75.55 & 57.62 & \textbf{$-$17.93} \\
 & Either & 81.82 & 80.63 & $-$1.19 \\
\bottomrule
\end{tabularx}

\end{minipage}

\subsection{Comparison with Token Compression Methods}
\label{sec:supp_vis_pruning}

\begin{figure}[t]
\centering
\includegraphics[width=0.94\linewidth]{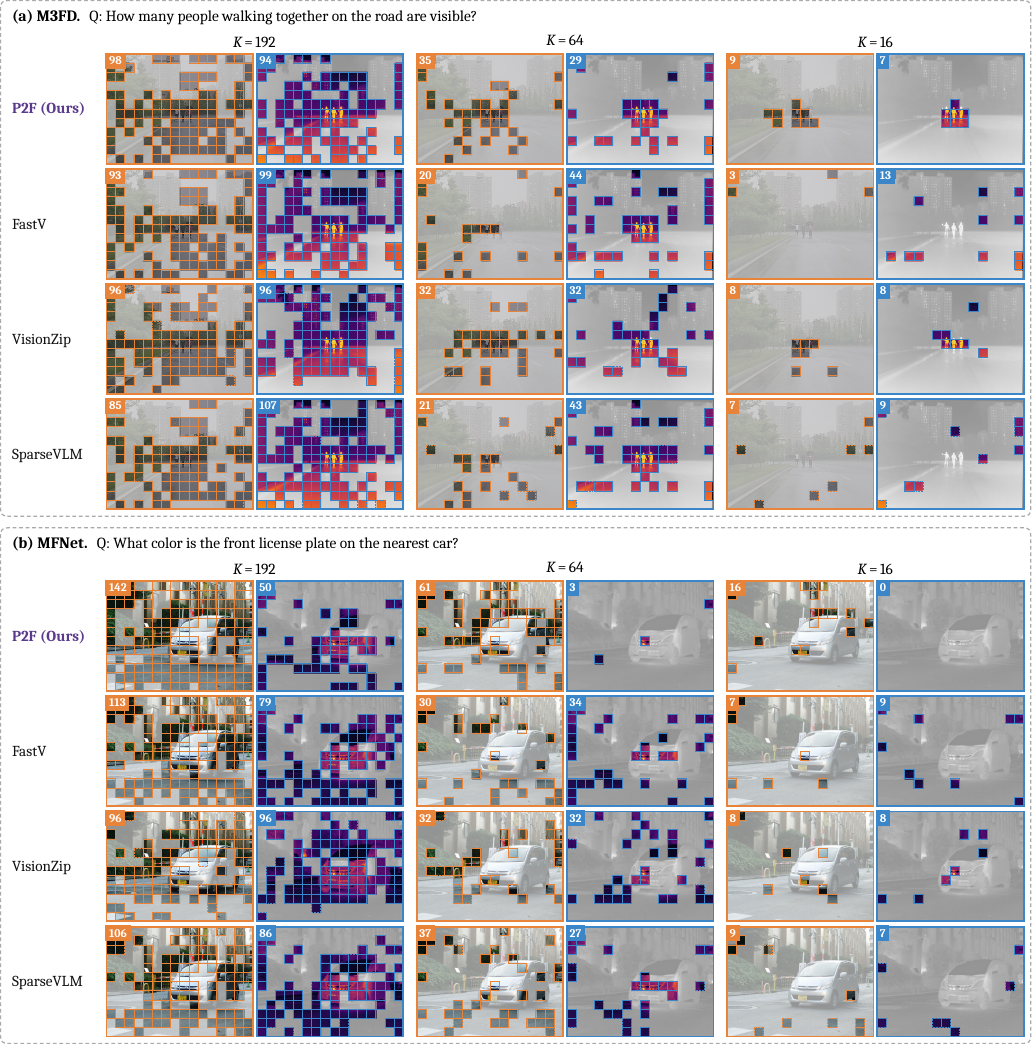}
\caption{\textbf{Kept tokens of P2F and three token compression methods}
at $K=192$, 64, and 16 on RGB--thermal test questions.
The baselines are the FT variants of Tab.~\ref{tab:pruning_comparison}.
Kept RGB tokens keep their colors (orange outlines), kept thermal tokens use
an inferno map (blue outlines), and pruned regions are faded; dotted outlines
mark merged context tokens, and tags count the kept tokens from each
sensor.}
\label{fig:supp_prune_a}
\end{figure}

\begin{figure}[p]
\centering
\includegraphics[width=0.94\linewidth]{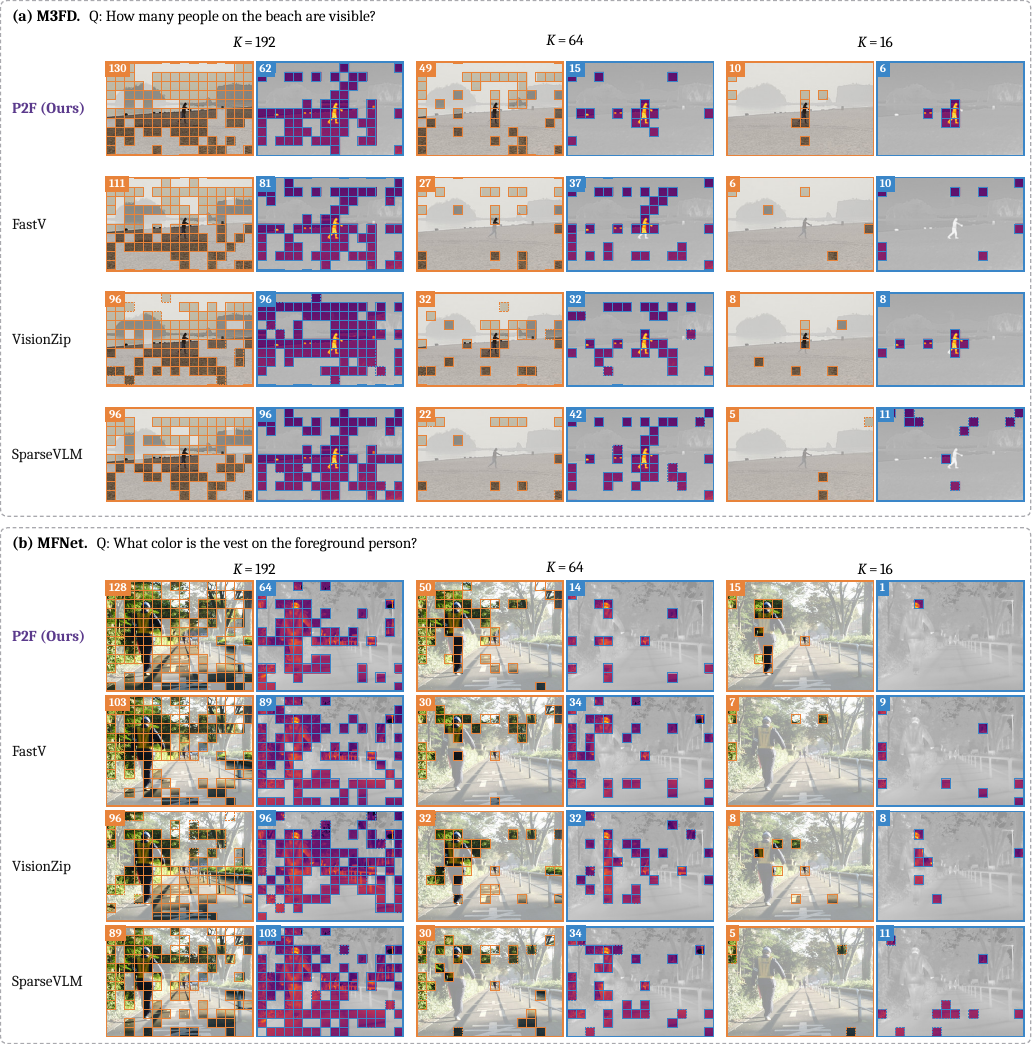}
\caption{\textbf{Kept tokens of P2F and three token compression methods}
(continued). Displays follow Fig.~\ref{fig:supp_prune_a}.}
\label{fig:supp_prune_b}
\end{figure}

\begin{figure}[p]
\centering
\includegraphics[width=0.94\linewidth]{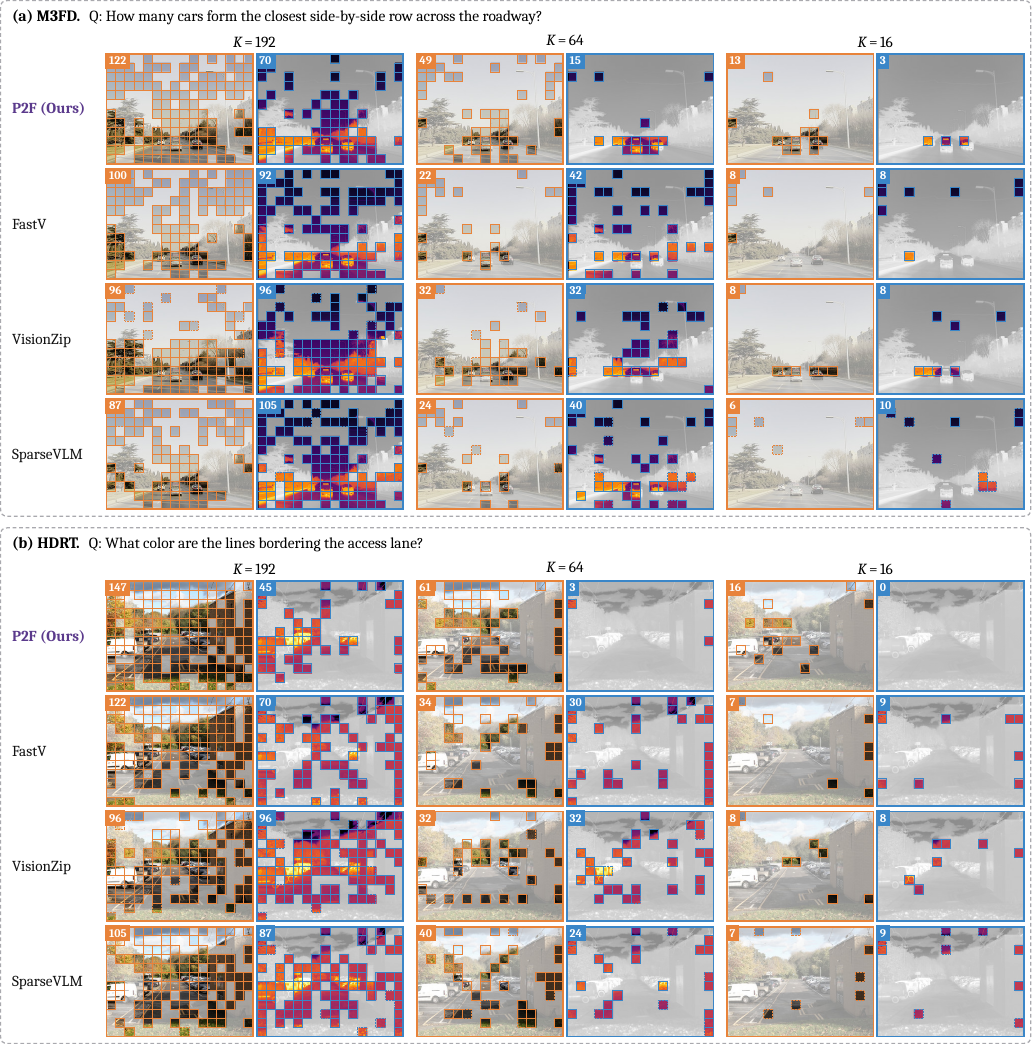}
\caption{\textbf{Kept tokens of P2F and three token compression methods}
(continued). Displays follow Fig.~\ref{fig:supp_prune_a}.}
\label{fig:supp_prune_c}
\end{figure}

Figs.~\ref{fig:supp_prune_a}--\ref{fig:supp_prune_c} extend
Fig.~\ref{fig:pruning} of the main paper to six more RGB--thermal test
questions, three about colors and three about counts, from M3FD, MFNet, and
HDRT.
The scenes were selected for legibility, not by whether the answers are
correct.
At $K=192$, all methods keep tokens across most of both images; as the budget
shrinks, P2F concentrates on the queried objects and on the sensor that shows
them.
At 16 tokens, it spends 15 or 16 of the 16 tokens on RGB for the three color
questions, whereas FastV and SparseVLM spend 7 to 11 of them on thermal
tokens.
For the three counting questions, P2F keeps 3 to 7 thermal tokens, placed on
the people or cars being counted, \eg, on the group walking on the road in
Fig.~\ref{fig:supp_prune_a}(a).
FastV and SparseVLM rank tokens by attention alone and still spread part of
the budget over background regions such as the road edges, and VisionZip keeps
8 tokens from each sensor regardless of the question.

\end{document}